\documentclass{article}
\usepackage{iclr2027_conference,times}

\usepackage{amsmath}
\usepackage{amssymb}
\usepackage{bbm}
\usepackage{booktabs}
\usepackage{array}
\usepackage{graphicx}
\usepackage{hyperref}
\usepackage{url}
\usepackage{placeins}
\usepackage{tikz}
\usetikzlibrary{positioning,arrows.meta}

\title{Curse of Corpus: Do Models Reason Beyond Counting and Composition?}

  \author{Subrata Ashe\thanks{Corresponding author: \texttt{sashe@meta.com}},  \quad
  Thomas Rochman,  \quad
  Naren Nallapareddy,  \quad
  Adhithya Ravichandran \\
  Meta, 1 Meta Way, Menlo Park, California, USA \\
  \texttt{\{sashe, rochmant, narennreddy, adhir\}@meta.com}
  }
\iclrfinalcopy

\begin{document}
\maketitle
\lhead{Submitted to ICLR 2027}

\begin{abstract}
Process reward models are often evaluated with step-level AUROC, computed per corpus or averaged over corpora. Under the absorbing-label convention, which marks the first incorrect step and every later step as incorrect, this number can reward a verifier that reads no reasoning but knows where a step sits in a solution. Pooled over several corpora, it also rewards knowing which corpus a step came from. Because AUROC is an average over pairs of steps, both shortcuts can be measured exactly. On our held-out set under absorbing labels, 93.84\% of the pairs compare steps from different corpora, and a scorer that reads no text and knows only the corpus, fit on a separate split, reaches pooled AUROC 0.9228, against 0.9151 for a fine-tuned 31B verifier. Imposing absorbing labels on otherwise identical data raises the AUROC of a position-only score by as much as 0.3124. We propose $A_{\mathrm{hazard}}$, a family of first-error metrics whose headline form keeps each solution only up to its first error and compares that error only with correct steps from the same corpus, at the same position, in solutions of the same length. Any scorer built from corpus, position and length then scores exactly 0.5, while two trained verifiers keep 0.7723 and 0.7304. In a prespecified best-of-8 test, graded only by final answers, 19 pairs of scorers differ clearly in how often they pick a correct solution. The headline agrees with the test on 18 of these pairs, and pooled AUROC on at most 13. AUROC averaged over corpora agrees on all 19 with native labels but on as few as 11 with absorbing labels, while the headline is the same under either labeling.
\end{abstract}

\section{Introduction}
\label{sec:introduction}

A process reward model (PRM) scores the intermediate steps of a reasoning trace, and these scores are used to diagnose errors, rank candidate solutions and select checkpoints. A common way to evaluate a PRM is step-level AUROC, the probability that an incorrect step receives a higher error score than a correct one. It is reported per corpus \citep{xia2025evaluating} or macro-averaged over corpora \citep{shi2026stepwise}, and a multi-source evaluation can also compute it once over the mixed set. AUROC needs no threshold, but its value still depends on how the steps are labeled and on which steps it compares.

Many process-supervision corpora use \emph{absorbing labels}: the first incorrect step and every step after it are marked incorrect, so a label says that the solution has already gone wrong, not that this step is wrong. Later steps have had more chances to follow an error, so a scorer can gain AUROC from position alone without reading the reasoning. We call this \emph{position leakage}, and it affects per-corpus AUROC too: on PRM800K, per-corpus AUROC ranks a text-blind position rule above two fine-tuned verifiers, both of which beat the rule when reranking solutions to the same problem (Section~\ref{sec:decisions}). Pooling corpora adds a second shortcut, because pooled AUROC also compares steps from different corpora, which differ in error rate and score scale. Unlike position leakage, this second shortcut arises only when steps from different corpora are compared.

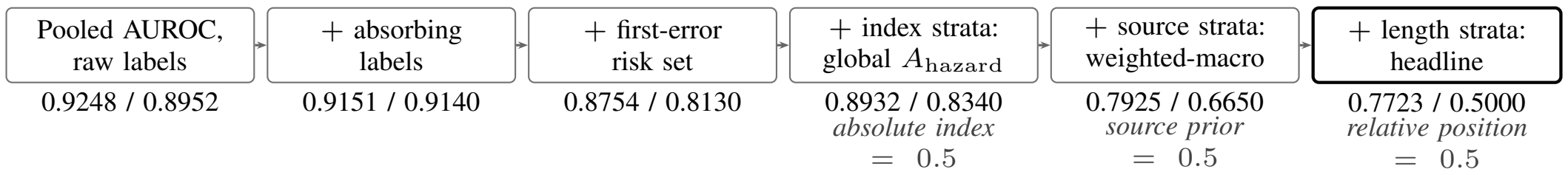
\begin{figure}[t]
\centering
\begin{tikzpicture}[node distance=3pt,
  est/.style={draw=black!55, rounded corners=1.5pt, align=center, font=\scriptsize, text width=60pt, minimum height=19pt, inner sep=1.5pt},
  arr/.style={-{Stealth[length=2.5pt]}, black!60, semithick},
  val/.style={font=\scriptsize, align=center, text width=62pt, inner sep=0.5pt},
  gone/.style={font=\scriptsize, align=center, text width=62pt, inner sep=0.5pt, text=black!75}]
\node[est] (e1) {Pooled AUROC,\\raw labels};
\node[est, right=of e1] (e2) {$+$ absorbing\\labels};
\node[est, right=of e2] (e3) {$+$ first-error\\risk set};
\node[est, right=of e3] (e4) {$+$ index strata:\\global $A_{\mathrm{hazard}}$};
\node[est, right=of e4] (e5) {$+$ source strata:\\weighted-macro};
\node[est, right=of e5, draw=black, thick] (e6) {$+$ length strata:\\headline};
\foreach \a/\b in {e1/e2,e2/e3,e3/e4,e4/e5,e5/e6} \draw[arr] (\a) -- (\b);
\foreach \n/\v in {e1/{0.9248 / 0.8952},e2/{0.9151 / 0.9140},e3/{0.8754 / 0.8130},e4/{0.8932 / 0.8340},e5/{0.7925 / 0.6650},e6/{0.7723 / 0.5000}}
  \node[val, below=1.5pt of \n] (v\n) {\v};
\node[gone, below=0pt of ve4] {\textit{absolute index}\\$=0.5$};
\node[gone, below=0pt of ve5] {\textit{source prior}\\$=0.5$};
\node[gone, below=0pt of ve6] {\textit{relative position}\\$=0.5$};
\end{tikzpicture}
\caption{Each box of this estimand ladder adds one restriction to the box before it, evaluated on held-out data. The numbers give Gemma 4 31B and the best text-blind control, and the italic label names the control that the restriction returns to exactly 0.5. Table~\ref{tab:ablation-path} gives every value.}
\label{fig:ladder}
\end{figure}

Both shortcuts can be measured exactly, because AUROC is an average over pairs of one incorrect and one correct step. On our held-out set, 93.84\% of these pairs compare steps from different corpora, and in exactly that group a scorer that reads no text and knows only the corpus beats both trained verifiers whose per-step scores we retained (Section~\ref{sec:pair-budget}, Table~\ref{tab:pair-budget-main}). We therefore measure \emph{first-error discrimination}, how reliably a verifier scores the step that first breaks a correct prefix above correct steps, with $A_{\mathrm{hazard}}$ (Section~\ref{sec:methodology}). It keeps each solution only up to its first error and compares that error only with correct steps at the same position. Its source-aware forms also require the same corpus, and our headline form further requires solutions of the same length. Each restriction removes one shortcut exactly: any scorer built from corpus, position and length scores 0.5, while trained verifiers stay well above it (Figure~\ref{fig:ladder}).

On validation, pooled AUROC resolves a difference between two models that no first-error metric resolves, and it misses one that those metrics resolve (Section~\ref{sec:model-rankings}). We examine six cases in which an AUROC summary and the headline $A_{\mathrm{hazard}}$ prefer different scorers. Best-of-2 reranking, the comparison a PRM makes in best-of-$n$ search, resolves four of them and sides with the headline in three, and a prespecified best-of-8 test on fresh solutions judged by their final answers resolves three and sides with it in two (Section~\ref{sec:decisions}). The best-of-8 test resolves 19 scorer pairs. The headline agrees with the test on 18 of them and pooled AUROC on at most 13, so the test can distinguish between the headline and pooled AUROC. Removing shortcuts does not turn a ranking metric into a localization measure. On a matched training run, every ranking metric reports a gain while the accuracy of the highest-scoring step at naming the first error falls (Section~\ref{sec:matched-training}).

Our contributions are (i) an exact decomposition of pooled step AUROC by pair type, which measures how much of it compares different corpora and different positions; (ii) a controlled measurement of position leakage, with text-blind controls for position and corpus; (iii) the $A_{\mathrm{hazard}}$ family, whose invariances are exact and whose restrictions we ablate one at a time; (iv) paired evidence that a ranking metric and a first-error readout can disagree in sign about whether training helped; and (v) an evaluation protocol checked against within-problem reranking and a prespecified final-answer best-of-8 test.

\section{Background}
\label{sec:background}

\subsection{Process supervision and step labels}

 Outcome supervision grades a solution by its final answer \citep{cobbe2021training}, while process supervision grades intermediate steps so that a verifier can identify where a solution fails \citep{uesato2022solving,lightman2024lets}. Benchmarks measure this differently: ProcessBench asks for the first-error location and reports the harmonic mean of accuracy on erroneous and correct traces \citep{zheng2025processbench}, PRMBench reports a composite score \citep{song2025prmbench}, and Hard2Verify aggregates step predictions across responses \citep{pandit2026hard2verify}. ReasonEval reports step-level AUC per meta-evaluation set \citep{xia2025evaluating}, and concurrent work reports it per corpus together with the macro average \citep{shi2026stepwise}. Labels differ too. A \emph{local} label judges the step itself and can return to correct after an earlier error, while an \emph{absorbing} label judges whether the prefix is still valid, which matches the definition ``whether the steps so far are correct'' \citep{uesato2022solving} and the first-error strategy of \citet{lu2024autopsv}. PRM800K has the absorbing shape because annotation stops after the first negative step \citep{lightman2024lets}, whereas Monte Carlo labels can recover because they estimate each step from rollout success \citep{wang2024mathshepherd}. Neither target is universally correct: local labels measure step correctness, and absorbing labels measure prefix validity.

\subsection{Shortcut diagnostics}

Withholding an intended input is a standard test of a benchmark. Hypothesis-only classifiers reveal artifacts in natural-language inference \citep{gururangan2018annotation}, reading-comprehension systems can answer without the passage \citep{kaushik2018howmuch}, and visual question answering systems exploit priors without the image \citep{goyal2017making}, all of which reflects properties of the data as well as of the models \citep{geirhos2020shortcut}. For PRMs, deleting the text of a step can leave verifier scores nearly unchanged \citep{ma2025what}, and CROP reaches 0.992 step AUROC on PRM800K with a proxy that combines surface counts, absolute and normalized position, and trace length \citep{cheung2026conformal}. Because CROP combines these inputs, it cannot say which of them carries the signal, whereas our controls read no text, separate position from corpus, and intervene on the labels themselves.

\subsection{Statistical roots}
Comparing ranks only within groups that share a nuisance variable follows the van Elteren test \citep{vanelteren1960combination} and covariate-adjusted ROC analysis \citep{janes2008adjusting}, and treating the first error as an event among solutions that have not yet failed follows discrete-time survival analysis \citep{cox1972regression,allison1982discrete} and the incident/dynamic ROC estimand of \citet{heagerty2005survival}. We combine that risk set with exact-index strata and Mann--Whitney pair weighting \citep{mannwhitney1947,bamber1975}.

\section{Methodology}
\label{sec:methodology}

Pooled step AUROC rewards a verifier for knowing \emph{where} a step sits and \emph{which corpus} it came from, rather than whether \emph{this} step breaks a correct prefix. We remove these shortcuts with three restrictions: we keep each solution only up to its first error (Section~\ref{sec:first-error-risk-set}), compare a first error only with correct steps at the same index (Section~\ref{sec:index-stratified-auc}), and make these comparisons within one source and, in our headline form, within solutions of the same length (Section~\ref{sec:source-aggregation}). Appendix~\ref{app:ig-details} adds a complementary prediction test.

\subsection{Problem formulation}
\label{sec:problem-formulation}

Let $t\in\{1,\ldots,N\}$ index reasoning traces. Trace $t$ comes from source $d_t$ and has $T_t$ steps, indexed by $i\in\{0,\ldots,T_t-1\}$. Let $c_{t,i}\in\{0,1\}$ be the dataset's native step label, which in local annotations says whether step $i$ itself is correct, regardless of earlier steps. The \emph{first error} and the \emph{absorbing label} are
\begin{align}
f_t&=\min\bigl(\{i:c_{t,i}=0\}\cup\{T_t\}\bigr),
\label{eq:first-error}\\
a_{t,i}&=\mathbbm{1}[i<f_t].
\label{eq:absorbing-label}
\end{align}
If $f_t=T_t$, the trace has no labeled error. Under absorbing labels the first error and every later step receive $a_{t,i}=0$, so the label says that the prefix is already invalid, not that this step is wrong.

Let $s_{t,i}\in\mathbb{R}$ be a verifier score, with larger values meaning stronger evidence of error. \emph{Pooled AUROC} is the probability, with half credit for ties, that a randomly chosen incorrect step scores higher than a randomly chosen correct step. Its pairs can cross both step positions and sources, which is exactly what lets position and source leak in.

\paragraph{Worked example.} A five-step trace whose first error is step 2 has $f_t=2$, local labels $c=(1,1,0,\cdot,\cdot)$ and absorbing labels $a=(1,1,0,0,0)$. Only steps 0 to 2 tell us where the trace first broke. Steps 3 and 4 are labeled incorrect whatever their text says, and every metric below is built on this observation.

\subsection{First-error risk set}
\label{sec:first-error-risk-set}

For each trace, we keep the steps up to and including its first error:
\begin{equation}
\mathcal{R}_t=\{i:0\le i<T_t,\ i\le f_t\},
\qquad
h_{t,i}=\mathbbm{1}[i=f_t].
\end{equation}
A trace with an error contributes its correct prefix as non-events ($h_{t,i}=0$) and its first incorrect step as its single event ($h_{t,i}=1$). A fully correct trace contributes all of its steps as non-events. We drop the steps after the first error because neither absorbing labels nor first-error annotations say whether they contain a new error. We write $\mathcal{R}=\{(t,i):i\in\mathcal{R}_t\}$ for the pooled risk set. Restricting to $\mathcal{R}$ changes the task from detecting an invalid prefix to detecting the first error, given that the prefix so far is correct.

\subsection{Index-stratified discrimination}
\label{sec:index-stratified-auc}

Within $\mathcal{R}$, we compare only steps at the same index. At index $i$, let $\mathcal{P}_i$ and $\mathcal{N}_i$ be the traces with $h_{t,i}=1$ and $h_{t,i}=0$, of sizes $n_i^+$ and $n_i^-$. With the tie-corrected pair score $\psi(a,b)=\mathbbm{1}[a>b]+\tfrac{1}{2}\mathbbm{1}[a=b]$,
\begin{equation}
A_i=\frac{1}{n_i^+n_i^-}\sum_{u\in\mathcal{P}_i}\sum_{v\in\mathcal{N}_i}\psi(s_{u,i},s_{v,i}),
\qquad
A_{\mathrm{hazard}}=\frac{\sum_i n_i^+n_i^-A_i}{\sum_i n_i^+n_i^-}.
\label{eq:a-hazard}
\end{equation}
$A_{\mathrm{hazard}}$ is therefore the probability that a first error scores higher than a correct step at the same index, with ties split, averaged over all such pairs. Indices with only one class contribute no pairs.

\paragraph{Why does position alone scores 0.5?} If a scorer depends only on the index, $s_{t,i}=g(i)$, every pair at the same index ties, so $A_{\mathrm{hazard}}=\tfrac{1}{2}$ exactly. Position can no longer pass for error detection. Features that vary within an index, such as trace length, can still help a scorer, and Section~\ref{sec:source-aggregation} removes that last positional cue.

\subsection{Which variant is being reported?}
\label{sec:source-aggregation}

The variants in this paper differ only in which steps they use, which pairs they compare and how they weight those pairs (Table~\ref{tab:estimands}). The macro forms of AUROC compute $A_d$, the AUROC within source $d$, and average it over sources, either equally (mean-macro) or by the number of within-source pairs (weighted-macro):
\begin{equation}
A_{\mathrm{AUROC}}^{\mathrm{mean}}=\frac{1}{|\mathcal{D}|}\sum_{d\in\mathcal{D}}A_d,
\qquad
A_{\mathrm{AUROC}}^{\mathrm{weighted}}=\frac{\sum_{d\in\mathcal{D}}m_d^+m_d^-A_d}{\sum_{d\in\mathcal{D}}m_d^+m_d^-},
\label{eq:macro-auroc}
\end{equation}
where $m_d^+$ and $m_d^-$ count the incorrect and correct steps of source $d$. We compute them under both raw ($c_{t,i}$) and absorbing ($a_{t,i}$) labels. Equation~\eqref{eq:a-hazard} defines \emph{global} $A_{\mathrm{hazard}}$, which can still compare steps from different sources. Its source-aware forms define $A_{d,i}$ and $n_{d,i}^{\pm}$ like $A_i$ and $n_i^{\pm}$ but use only traces from source $d$. With $A_{\mathrm{hazard}}^{(d)}=\sum_i n_{d,i}^+n_{d,i}^-A_{d,i}\big/\sum_i n_{d,i}^+n_{d,i}^-$, they aggregate in the same two ways,
\begin{equation}
A_{\mathrm{hazard}}^{\mathrm{mean}}=\frac{1}{|\mathcal{D}_H|}\sum_{d\in\mathcal{D}_H}A_{\mathrm{hazard}}^{(d)},
\qquad
A_{\mathrm{hazard}}^{\mathrm{weighted}}=\frac{\sum_d\sum_i n_{d,i}^+n_{d,i}^-A_{d,i}}{\sum_d\sum_i n_{d,i}^+n_{d,i}^-},
\label{eq:macro-hazard}
\end{equation}
and both give exactly 0.5 to any scorer that depends only on source and index. The source set $\mathcal{D}_H$ is fixed in advance. If an expected source has no comparable pair, the mean-macro estimate is undefined rather than averaged over fewer sources. A bootstrap draw in which the estimate is undefined is withheld, so the mean-macro interval is conditional on every source having a comparable pair, and we report how many draws are withheld (Appendix~\ref{app:uncertainty}).

\begin{table}[t]
\caption{The variants we report differ only in the steps they use, the pairs they compare and how they weight those pairs. The last row is our headline metric, and the row above it is its index-only form.}
\label{tab:estimands}
\centering
\small
\setlength{\tabcolsep}{4pt}
\begin{tabular}{@{}llll@{}}
\toprule
Metric & Steps used & Pairs compared & Weighting \\
\midrule
Pooled AUROC & all labeled steps & any incorrect and any correct step & per pair \\
Mean-macro AUROC & all labeled steps & same source & per source \\
Weighted-macro AUROC & all labeled steps & same source & per pair \\
Global $A_{\mathrm{hazard}}$ & risk set $\mathcal{R}$ & same index & per pair \\
Mean-macro $A_{\mathrm{hazard}}$ & risk set $\mathcal{R}$ & same source and index & per source \\
Weighted-macro $A_{\mathrm{hazard}}$ & risk set $\mathcal{R}$ & same source and index & per pair \\
\textbf{Length-stratified $A_{\mathrm{hazard}}$} & risk set $\mathcal{R}$ & same source, index and length & per pair \\
\bottomrule
\end{tabular}
\end{table}

\paragraph{Length strata: the headline.} Index strata leave one positional cue. At the same index, a step in a short solution is closer to its end than a step in a long one, and in corpora that stop annotating at the first error, the end of a flawed solution is exactly where its error is. Our headline, \emph{length-stratified} $A_{\mathrm{hazard}}$, therefore compares steps only within strata of source, index and trace length:
\begin{equation}
A_{\mathrm{hazard}}^{\mathrm{len}}=\frac{\sum_{d,i,T}n_{d,i,T}^+n_{d,i,T}^-A_{d,i,T}}{\sum_{d,i,T}n_{d,i,T}^+n_{d,i,T}^-},
\label{eq:length-hazard}
\end{equation}
where $A_{d,i,T}$ and $n_{d,i,T}^{\pm}$ use only traces from source $d$ with $T_t=T$. Any scorer of the form $g(d_t,i,T_t)$ receives exactly 0.5, including relative position $i/T_t$ and any rule based on how many steps remain. We call weighted-macro $A_{\mathrm{hazard}}$, which omits length strata, the \emph{index-only} form. Both forms weight each stratum by its comparable pairs, so they measure first-error discrimination in the evaluated mixture of sources; on held-out data, Math-Shepherd and PRM-Clinic supply 38.3\% and 33.6\% of the headline's pairs. In corpora that stop annotating at the first error, a flawed solution's annotated length ends at that error, so there the headline compares the last annotated step of a flawed solution with the last step of a clean solution of the same length (Appendix~\ref{app:length-strata}). It is therefore a conditional target rather than a control for natural solution length. Its guarantee holds under any segmentation of solutions into steps, but its value depends on the segmentation: truncating every held-out trace after its first error leaves the index-only form unchanged and moves Gemma's headline from 0.7723 to 0.7115 (Appendix~\ref{app:segmentation}).

\section{Experimental setup}
\label{sec:experimental-setup}

\subsection{Data construction}
We use eight process-supervision sources: ActPRM~\citep{duan2025actprm}, Double Delta~\citep{shen2026multifidelity}, Math-Shepherd~\citep{wang2024mathshepherd}, Med-PRM~\citep{yun2025medprm}, MMLU-Pro-CoT~\citep{wang2024mmlu}, PRM800K~\citep{lightman2024lets}, PRM-Clinic~\citep{wang2024prmclinic} and Qwen ProcessBench~\citep{zheng2025processbench}. The training collection has 25{,}039 traces and 207{,}490 supervised step examples, and records are split by source and question, so alternative solutions to one question in a source never cross splits. Models are evaluated on a fixed held-out set of 5{,}389 traces and 40{,}475 steps from seven sources, with at most 1{,}000 traces per source. Because the split is made within each source, a task that two corpora share can cross it: an exact-match audit finds 7 tasks shared with training, covering 229 held-out traces (4.25\%), almost all PRM800K problems that also appear in Qwen ProcessBench. Excluding them changes no held-out conclusion that we can recompute (Appendix~\ref{app:training-details}). The validation set has 1{,}891 traces from all eight sources, and the corpus audit of Section~\ref{sec:position-audit} uses the complete labeled test partition of 55{,}524 traces (Appendix~\ref{app:training-details}).

\subsection{Text-blind controls}
None of our three controls reads the question or the reasoning. The \emph{absolute-index} control scores step $i$ as $i$. The \emph{relative-position} control scores it as $i/T_t$, so it also knows the trace length. The \emph{source-prior} control assigns every step of a source the share of that source's traces that contain a labeled error, without smoothing or clipping. We fit it on the evaluation data, where it shows what source identity alone can provide, and also on the validation split, applied unchanged to the held-out set, where it is a deployable scorer (Appendix~\ref{app:source-prior}).

\subsection{Models and training}
We evaluate five model families: Qwen3.6-27B \citep{qwenteam2026qwen36}, Gemma 4
31B \citep{gemmateam2026gemma4}, gpt-oss-20b \citep{openai2025gptoss}, GLM-4.7-Flash \citep{glmteam2025glm45}, and Muse Glimmer 30B \citep{meta2026museglimmer}. The unadapted diagnostic uses each released base model without an adapter and the trained experiment uses one LoRA run from each family. A separate public-PRM comparison evaluates Math-Shepherd 7B \citep{wang2024mathshepherd}, Qwen2.5-Math-PRM-7B
\citep{zhang2025lessons}, and Qwen2.5-Math-7B-PRM800K \citep{zheng2025processbench} through their native scoring interfaces (Appendix~\ref{app:public-prm}).

Every trained model uses LoRA rank 32, scaling parameter 64, dropout 0.05, and
peak learning rate $2\times10^{-4}$. Gemma and gpt-oss follow a matched
2{,}300-step schedule. Qwen, GLM, and Muse use architecture-specific batch
configurations and training horizons, so we treat them as replications rather
than members of the matched comparison. Appendix~\ref{app:training-details}
gives the remaining settings.

\subsection{Scoring protocols}
The \emph{unadapted} diagnostic scores each released base model by appending \texttt{Verdict:} to the question and solution prefix and comparing the likelihoods of \texttt{VALID} and \texttt{INVALID}. The \emph{trained} experiment fine-tunes one LoRA adapter per family, and a trained verifier writes a short rationale before it is scored the same way at its \texttt{Verdict:} marker. Every trained model is selected by the same rule, the best raw mean-macro AUROC on a 352-trace validation subset with at least 99\% score coverage in every source, so held-out data never enter selection (Appendix~\ref{app:selection}).

Intervals are 95\% percentile intervals from paired bootstrap resamples of problem groups, stratified by source, so that alternative solutions to one question stay together (Appendix~\ref{app:uncertainty}). We call a difference \emph{resolved} when its interval excludes zero.

\section{Results}
\label{sec:results}

\subsection{Absorbing labels amplify position leakage}
\label{sec:position-audit}

We score every step of the test partition by its relative position $i/T_t$ alone and then impose absorbing labels, keeping each question, trace, score, trace length and first-error location fixed. On the four corpora that are already absorbing, nothing moves. On the two corpora whose labels most often recover after an error, the AUROC of the position-only score rises sharply, from 0.6644 to 0.9768 on Double Delta and from 0.4900 to 0.7148 on PRM-Clinic. On Math-Shepherd, where few traces recover, it moves slightly the other way, so absorption can create a large positional advantage but does not do so in every corpus (Appendix~\ref{app:label-intervention}).

Med-PRM offers a different, paired test, because the corpus provides several step annotations of the same 25{,}667 traces and 150{,}810 steps \citep{yun2025medprm}. Its \emph{soft} label is the share of sampled continuations from a step that reach the correct answer, which we binarize at 0.5, and such rollout-based labels often return to correct after an error. Its \emph{Llama} label is a separate binary annotation that recovers far less often. With the questions, steps and trace lengths identical, the relative-position control scores 0.4981 under the soft labels and 0.8281 under the Llama labels. Only the annotation differs.

\subsection{Most pooled comparisons cross corpora}
\label{sec:pair-budget}

AUROC is a Mann--Whitney statistic, an average over pairs of one incorrect and one correct step, so splitting the pairs splits the statistic exactly. Writing $S$ for pairs that share a source and an index, $D$ for pairs that share only a source, and $X$ for pairs that cross sources,
\begin{equation}
A_{\mathrm{pooled}}=\frac{P_SA_S+P_DA_D+P_XA_X}{P_S+P_D+P_X},
\label{eq:pair-budget}
\end{equation}
where $P$ counts the pairs in a bucket and $A$ is the AUROC within it. Table~\ref{tab:pair-budget-main} applies this decomposition to the held-out set under absorbing labels.

\begin{table}[t]
\caption{We split pooled AUROC on the held-out set by pair type under absorbing labels, and the three buckets recombine exactly to the pooled value in the last row.}
\label{tab:pair-budget-main}
\centering
\small
\setlength{\tabcolsep}{4pt}
\begin{tabular}{lrrrrr}
\toprule
Pair bucket & Share & Gemma & gpt-oss & Source prior & Rel.\ position \\
\midrule
same source, same index ($S$) & 0.59\% & 0.7679 & 0.6947 & 0.5000 & 0.6447 \\
same source, other index ($D$) & 5.58\% & 0.8113 & 0.7417 & 0.5000 & 0.8221 \\
different source ($X$) & 93.84\% & 0.9222 & 0.8604 & 0.9412 & 0.6086 \\
\midrule
pooled & 100\% & 0.9151 & 0.8528 & 0.9140 & 0.6208 \\
\bottomrule
\end{tabular}
\end{table}

Almost all of the 371{,}765{,}485 pairs cross sources, and that is exactly the bucket a text-blind scorer wins. The source prior scores exactly 0.5 within sources but 0.9412 across them, so its pooled AUROC of 0.9140 sits level with Gemma's 0.9151 and well above gpt-oss. Fit on the validation split and applied unchanged, it reaches 0.9228, so the result does not come from fitting the control to the test labels. Position leaks within sources too: on pairs from one source at different indices, relative position beats both verifiers. The pattern does not depend on one source or one split. Leaving out any single source keeps the same-index share between 0.53\% and 1.08\%, and on the eight-source validation set 90.7\% of the comparisons made by global $A_{\mathrm{hazard}}$ cross sources (Appendix~\ref{app:pair-budget}). On ProcessBench, with its first-error annotations expanded to absorbing labels, relative position reaches step AUROC 0.7067 to 0.7684 within each of its four subsets, and the headline gives it exactly 0.5 (Appendix~\ref{app:processbench}).

\subsection{The metric decides which model wins}
\label{sec:model-rankings}
\label{sec:text-blind-controls}

\paragraph{Unadapted models.} On the 15{,}301 validation steps, pooled raw AUROC ranks the source prior above all five unadapted models, and it ranks the absolute-index control above four of them (Appendix~\ref{app:unadapted-full}). Macro aggregation, the usual repair, does not help, because under mean-macro absorbing AUROC relative position ranks first of all eight scorers. Only the source-aware $A_{\mathrm{hazard}}$ forms give both the source prior and the absolute-index control exactly 0.5. The metric also decides which differences between models are real. Pooled raw AUROC puts Qwen 0.0847 above Gemma, with interval $[0.0749,0.0954]$, while no first-error metric resolves it. For Muse and GLM the reverse happens: pooled AUROC is inconclusive, while every first-error metric favors Muse, weighted-macro $A_{\mathrm{hazard}}$ by 0.0597 $[0.0391,0.0794]$ (Table~\ref{tab:paired-diagnostic} in Appendix~\ref{app:unadapted-full}).

\paragraph{Trained verifiers.} On held-out data we compare the five trained verifiers with the index-only form, because three of them lack per-step scores (Table~\ref{tab:heldout-primary} in Appendix~\ref{app:additional-results}). Pooled AUROC flatters every verifier: its raw form exceeds raw mean-macro AUROC by 0.0963 to 0.1244, while the two macro forms differ by at most 0.0173, so most of the gap comes from comparisons across sources. Under each of the three metrics of Table~\ref{tab:heldout-primary}, the leading pairwise difference is unresolved, so the decision rule of our protocol (Section~\ref{sec:discussion}) names no winner. The aggregation rule alone still changes which verifier leads: global $A_{\mathrm{hazard}}$ is led by Muse, mean-macro by Gemma and weighted-macro by Qwen (Appendix~\ref{app:additional-results}). Mean-macro $A_{\mathrm{hazard}}$ is fragile because it gives every source equal weight. Double Delta's held-out risk set has 303 first errors but only four correct steps, so it has no comparable pair in 141 of 10{,}000 bootstrap draws, and dropping it moves the mean-macro lead from Gemma to Qwen. We therefore use mean-macro $A_{\mathrm{hazard}}$ only as a sensitivity check.

\subsection{Each restriction removes one shortcut}
\label{sec:ablation}

The remaining experiments use per-step scores, which the Gemma and gpt-oss runs retained, so they report the length-stratified headline. Table~\ref{tab:ablation-path} moves from pooled AUROC to the headline one restriction at a time on the held-out set.

\begin{table}[t]
\caption{We apply the restrictions cumulatively on the held-out set. Rows 5 and 6 aggregate the same comparisons in two ways, and row 7, our headline, adds length strata to row 5.}
\label{tab:ablation-path}
\centering
\small
\setlength{\tabcolsep}{4pt}
\begin{tabular}{lrrrrr}
\toprule
Metric & Gemma & gpt-oss & Source prior & Relative position & Absolute index \\
\midrule
Pooled AUROC, raw labels & 0.9248 & 0.8559 & 0.8952 & 0.6126 & 0.6270 \\
$+$ absorbing labels & 0.9151 & 0.8528 & 0.9140 & 0.6208 & 0.6146 \\
$+$ first-error risk set & 0.8754 & 0.8066 & 0.8130 & 0.4964 & 0.3603 \\
$+$ exact-index strata & 0.8932 & 0.8152 & 0.8340 & 0.6758 & 0.5000 \\
$+$ source strata, weighted & 0.7925 & 0.7324 & 0.5000 & 0.6650 & 0.5000 \\
$+$ source strata, mean & 0.7963 & 0.7269 & 0.5000 & 0.6803 & 0.5000 \\
$+$ trace-length strata & \textbf{0.7723} & \textbf{0.7304} & 0.5000 & 0.5000 & 0.5000 \\
\bottomrule
\end{tabular}
\end{table}

Reading the table from the top, switching to absorbing labels barely moves pooled AUROC, because only 1{,}558 held-out labels change. Restricting to the first-error risk set lowers every score and even pushes absolute index below chance, because a correct solution keeps all of its steps, and its late correct steps outscore first errors that come earlier in truncated flawed solutions. Comparing only steps at the same index returns absolute index to exactly 0.5, and comparing only within a source does the same for the source prior. From the risk set onward the label convention cannot matter, because these rows depend on the labels only through the first error, and both conventions place it at the same step in all 7{,}280 held-out and validation traces. Each control falls to 0.5 under exactly one restriction, while both verifiers stay far above it (Appendix~\ref{app:ablation-grid} gives the full grid), and the same restrictions leave all five unadapted models above 0.5 (Table~\ref{tab:heldout-path}).

\paragraph{Why length strata are needed.} Even after index and source strata, a scorer can still exploit how close a step is to the end of its solution, which matters wherever the error is the last labeled step. ActPRM and PRM800K stop annotating at the first error, so the first error of every flawed solution is its last retained step. On these two corpora relative position reaches index-only $A_{\mathrm{hazard}}$ of 0.9674 and 0.9649, above every verifier we can measure, including Gemma at 0.8837 and 0.8458, and the aggregate in Table~\ref{tab:ablation-path} hides this. With length strata the control falls to exactly 0.5 in every source, while Gemma keeps 0.8493 and 0.8147. The same holds for any rule based on closeness to the end: flagging only the final step, or scoring a step by how few steps remain, reaches 0.6386 and 0.6918 under the index-only form and exactly 0.5 with length strata. The price is wider intervals, because comparable pairs fall from 1{,}300{,}848 to 194{,}780, although 89.7\% of first errors keep at least one comparison. On the steps that both verifiers scored, Gemma's lead over gpt-oss nevertheless stays resolved at $+0.0442$ $[0.0218,0.0654]$ (Appendix~\ref{app:length-strata}). We therefore make the length-stratified form our headline.

\subsection{Ranking metrics can miss a drop in localization accuracy}
\label{sec:matched-training}

The matched Gemma and gpt-oss runs share data, effective batch, LoRA configuration and a 2{,}300-step schedule, so comparing early and late checkpoints asks whether training made each verifier better. Besides the ranking metrics, we track three readouts a practitioner would act on. \emph{Localization accuracy} is the share of erroneous traces whose earliest highest-scoring step is the first error. The \emph{ProcessBench-style} readout takes the first step scored above 0.5 as the predicted error \citep{zheng2025processbench}. \emph{Trace selection} is the AUROC of each trace's maximum step score. Figure~\ref{fig:trajectory} shows all 23 validation checkpoints, Table~\ref{tab:matched-main} in Appendix~\ref{app:divergence} summarizes the changes, and Table~\ref{tab:criterion-validity} correlates every metric with the three readouts over all 46 checkpoints of both runs.

\begin{figure}[t]
\centering
\includegraphics[width=\linewidth]{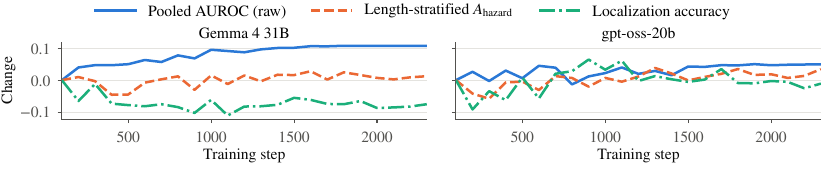}
\caption{The curves show the change from step 100 over the 23 validation checkpoints of the matched runs. For Gemma, pooled AUROC rises while localization accuracy drops by step 400 and stays down. Table~\ref{tab:trajectory-divergence} in Appendix~\ref{app:divergence-estimand} gives the endpoint intervals.}
\label{fig:trajectory}
\end{figure}

For Gemma, every ranking metric rises, though by less as nuisance is removed: pooled AUROC gains $+0.1074$ $[0.0999,0.1147]$, the index-only form $+0.0267$ $[0.0072,0.0466]$ and the headline gains $+0.0124$ $[-0.0180,0.0407]$; trace selection gains $+0.0673$ $[0.0497,0.0850]$
(Table~\ref{tab:trajectory-divergence}). Localization drops by step 400 and stays down, ending 0.0755 $[-0.1060,-0.0443]$ below step 100, where the
highest-scoring step is the first error in 43.5\% of erroneous traces and after it in 42.3\% (35.9\% and 51.0\% at step 2{,}300). This fits the
native labels: 83.8\% of training steps labeled incorrect follow the first error, so training mostly rewards noticing a solution has already gone
wrong (Appendix~\ref{app:training-details}). As step 100 is the localization peak, we also average five checkpoints per end: all six ranking
metrics rise, the headline by 0.0262 $[0.0048,0.0506]$, and localization falls by 0.0335 $[-0.0532,-0.0142]$, while ProcessBench-style accuracy
rises by 0.0273 $[0.0077,0.0485]$ on erroneous traces and falls on clean ones, so the loss is specific to the highest-scoring step
(Appendix~\ref{app:divergence} rules out ties and saturation). For gpt-oss, the localization change is unresolved at the endpoints and positive
when averaged, so contribution (iv) rests on Gemma alone.

\subsection{Do the estimands lead to different decisions?}
\label{sec:decisions}
\label{sec:heldout-replication}

Yes,in the six cases of Table~\ref{tab:decisions}, switching from an AUROC summary to the headline changes which scorer is preferred, and selection sides with the headline in three of the four cases that best-of-2 resolves and in two of the three that best-of-8 resolves.

Search and reranking compare candidates within one problem and never compare corpora, whereas repair needs the location of the error, which Section~\ref{sec:matched-training} measures directly. We therefore test the metrics against \emph{best-of-2 accuracy}. On the 127 held-out problems that have both a clean and a flawed solution according to the step labels (19{,}094 pairs), it is the probability that a scorer, using each solution's maximum step score, prefers the clean solution. The source prior gives every solution of a problem the same score, so its best-of-2 accuracy is exactly 0.5. Table~\ref{tab:decisions} lists six cases in which an AUROC summary and the headline prefer different scorers, and Appendices~\ref{app:heldout-full} and~\ref{app:decisions} give the full comparisons. Per-corpus or macro AUROC with native labels agrees with the headline in four of them; it differs in the third, where PRM800K's native labels are already absorbing, and in the sixth, where final-answer selection nominally sides with macro AUROC.

\begin{table}[t]
\caption{In each case an AUROC summary and the headline disagree about which scorer is better. Each downstream column names the scorer that a resolved difference favors, or neither, with the difference in its favor (first minus second scorer for neither). Best-of-8 is the prespecified final-answer test of Appendix~\ref{app:bon}, on PRM800K problems in the third row. $^{*}$ marks a resolved difference, and the rule is relative position.}
\label{tab:decisions}
\centering
\footnotesize
\setlength{\tabcolsep}{3pt}
\begin{tabular}{lllll}
\toprule
Comparison & AUROC picks & Headline & Best-of-2 & Best-of-8 \\
\midrule
Gemma vs.\ calibrated gpt-oss & gpt-oss (pooled) & Gemma & Gemma, $+0.0639^{*}$ & neither, $+0.0111$ \\
gpt-oss vs.\ source prior & prior (pooled) & gpt-oss & gpt-oss, $+0.1518^{*}$ & neither, $+0.0075$ \\
Gemma vs.\ rule on PRM800K & rule (per corpus) & Gemma & Gemma, $+0.1658^{*}$ & Gemma, $+0.0229^{*}$ \\
gpt-oss vs.\ rule on PRM-Clinic & rule (absorbing) & gpt-oss & rule, $+0.0554^{*}$ & n/a \\
Muse vs.\ GLM, unadapted & neither (pooled) & Muse & neither, $+0.0109$ & Muse, $+0.0143^{*}$ \\
Qwen vs.\ Gemma, unadapted & Gemma (raw macro) & Qwen & neither, $-0.0108$ & Gemma, $+0.0111^{*}$ \\
\bottomrule
\end{tabular}
\end{table}

The first case is the cleanest. Platt scaling fit per source on validation cannot change any ranking within a source, so best-of-2 and every source-aware metric stay identical. It still lifts gpt-oss's pooled AUROC above Gemma's, and pooled AUROC would then choose the verifier that reranks worse by 0.0639 $[0.0154,0.1074]$. In the second case, pooled AUROC ranks a scorer with no reranking value above a trained verifier. More broadly, five of the six standard AUROC summaries, and global $A_{\mathrm{hazard}}$, rank some text-blind control above gpt-oss with an interval excluding zero (two only nominally), while no source-aware $A_{\mathrm{hazard}}$ ranks a control above either verifier (Appendix~\ref{app:decisions}). Per-corpus AUROC is not immune either: on PRM800K it ranks the rule first, yet both verifiers beat the rule at best-of-2 (Appendix~\ref{app:decisions}). PRM-Clinic is the one exception: there shorter solutions are more often clean, so best-of-2 rewards a length cue that $A_{\mathrm{hazard}}$ excludes by design. With length held fixed, on the 2{,}600 same-length pairs across all 127 problems, the rule scores exactly 0.5 and the verifiers keep the order that $A_{\mathrm{hazard}}$ gives, Gemma ahead of gpt-oss by 0.0748 $[0.0188,0.1325]$. This is why our protocol always reports the text-blind controls beside the metric.

\paragraph{Unadapted models on held-out data.} We re-scored the five unadapted models on all 40{,}475 held-out steps with the forced-verdict protocol (Appendix~\ref{app:heldout-full}). A prespecified check required it to reproduce pooled raw AUROC and weighted-macro $A_{\mathrm{hazard}}$ on validation within 0.002; Qwen and Muse pass, while Gemma, GLM and gpt-oss differ by up to 0.0022, 0.0036 and 0.0120. Pooled raw AUROC again ranks the source prior first of eight scorers, although every model beats it at best-of-2 by 0.11 to 0.24. Qwen's resolved pooled lead over Gemma comes from comparisons across sources: the headline leaves only a nominal Qwen lead, $+0.0132$ $[0.0013,0.0261]$, and raw mean-macro AUROC favors Gemma (the last row of Table~\ref{tab:decisions}). The headline also resolves Muse over GLM, $+0.0343$ $[0.0139,0.0556]$, where pooled AUROC is inconclusive. Best-of-2 is too coarse to settle either pair (Appendix~\ref{app:heldout-full}), but every metric agrees with it in sign on the six model pairs it resolves.

\paragraph{Final-answer selection.} A best-of-8 selection among fresh solutions to PRM800K and MMLU-Pro problems (Appendix~\ref{app:bon}) resolves both prespecified pairs of unadapted models, by intervals that only just exclude zero: Muse beats GLM by $+0.0143$ $[0.0027,0.0265]$, as the headline and raw mean-macro AUROC predict, and Gemma beats Qwen by $+0.0111$ $[0.0006,0.0222]$, as raw mean-macro AUROC predicts and against the headline. Of the 45 pairs among the two trained verifiers, five unadapted models and three text-blind controls, the test resolves 19, and by point estimate pooled raw AUROC orders 12 of them the same way, the headline 18 and raw macro AUROC all 19. Most of pooled AUROC's disagreements rank the source prior above models that choose better than chance, so the test separates the headline from pooled AUROC but not from raw macro AUROC.

\section{Discussion}
\label{sec:discussion}

\begin{table}[t]
\centering
\begin{minipage}[c]{0.545\linewidth}
\centering
\footnotesize
\setlength{\tabcolsep}{1.5pt}
\begin{tabular}{@{}lll@{}}
\toprule
Metric & Scores exactly 0.5 & Suits \\
\midrule
Pooled AUROC & none & prefix validity, \\
 & & within one corpus \\
Macro AUROC & source prior & local labels \\
Global $A_{\mathrm{hazard}}$ & absolute index & diagnosis only \\
Macro $A_{\mathrm{hazard}}$ & index, source prior & sensitivity (3) \\
Length-strat.\ $A_{\mathrm{hazard}}$ & all three controls & first errors (1) \\
\midrule
Localization & none & repair (5) \\
Best-of-2 & source prior & search (5) \\
\bottomrule
\end{tabular}
\end{minipage}\hfill
\begin{minipage}[c]{0.44\linewidth}
\fbox{\parbox{\dimexpr\linewidth-2\fboxsep-2\fboxrule\relax}{\footnotesize
\textbf{Recommended protocol}\par\smallskip
\textbf{(1) Primary:} report length-stratified $A_{\mathrm{hazard}}$ with its pair count, and compare values only within one evaluation set. Any function of source, index and length scores exactly 0.5.\par
\textbf{(2) Decision rule:} call one verifier better only if the paired, source-stratified problem-group interval excludes zero, and otherwise report the difference as unresolved.\par
\textbf{(3) Sensitivity:} report weighted-macro $A_{\mathrm{hazard}}$ without length strata, and mean-macro with per-source pair counts and withheld draws.\par
\textbf{(4) Controls:} always report the three text-blind controls.\par
\textbf{(5) Readout:} add localization accuracy for repair and best-of-2 accuracy for search.}}
\end{minipage}
\caption{The left table lists the controls that each metric scores exactly 0.5 by construction and the use it suits (macro covers both forms, and numbers are protocol steps). The box gives the protocol our results support.}
\label{tab:guide}
\end{table}

Under absorbing labels, pooled AUROC measures whether invalid prefixes rank above valid ones, which differs from finding the step that broke a correct prefix. Macro aggregation removes comparisons across sources but keeps comparisons across positions, and global $A_{\mathrm{hazard}}$ does the opposite. Only the source-aware first-error metrics remove both, and only the length-stratified form also removes closeness to the end. Even then, no ranking metric measures where an error is, so the metric must follow the intended use (Table~\ref{tab:guide}).

\section{Conclusion}
\label{sec:conclusion}

Step-level AUROC can reward a verifier for knowing where a step sits and which corpus it came from, and because AUROC is an average over pairs, this can be measured from the labels before any verifier is trained. On our held-out set, a scorer that reads no text, fit on a separate split, reaches pooled AUROC 0.9228 under absorbing labels, against 0.9151 for a fine-tuned 31B verifier. The headline form of $A_{\mathrm{hazard}}$ removes these shortcuts by construction: every scorer built from corpus, position and solution length scores exactly 0.5, while trained verifiers stay well above it and best-of-2 reranking sides with it where pooled AUROC picks the worse scorer. Our final-answer test does not separate it from macro AUROC with native labels, which gives exactly 0.5 only to the source prior. As the matched run shows, removing shortcuts does not make a ranking metric measure localization. We therefore recommend reporting the headline $A_{\mathrm{hazard}}$ with its pair count, the three text-blind controls, and a direct readout whenever a verifier must locate errors.

\section*{AI Use Statement}

We used a generative AI assistant in a limited capacity, for polishing prose and for proofreading the manuscript. It was not used to generate research ideas, to design the experiments, or to produce the results. The authors reviewed the methodology, claims and numerical results.

\bibliography{related_work}
\bibliographystyle{iclr2027_conference}

\appendix

\FloatBarrier
\section{Exact model identifiers}
\label{app:model-identifiers}

Table~\ref{tab:model-identifiers} pins the revision of every released checkpoint
used in the unadapted-model diagnostic.

\begin{table}[htbp]
\caption{We pin the revision of every released checkpoint used in the unadapted-model diagnostic.}
\label{tab:model-identifiers}
\centering
\small
\begin{tabular}{ll}
\toprule
Model & Revision \\
\midrule
Qwen/Qwen3.6-27B
& \texttt{6a9e13bd6fc8f0983b9b99948120bc37f49c13e9} \\
google/gemma-4-31B-it
& \texttt{842da3794eaa0b77d5f08bae87a17459d91ff475} \\
zai-org/GLM-4.7-Flash
& \texttt{7dd20894a642a0aa287e9827cb1a1f7f91386b67} \\
openai/gpt-oss-20b
& \texttt{6cee5e81ee83917806bbde320786a8fb61efebee} \\
meta-models/Muse-Glimmer-30B
& \texttt{a4e59da52a7bc87ae7251dd5545c0dd437c44b68} \\
\bottomrule
\end{tabular}
\end{table}

\FloatBarrier
\section{Verifier prompt and scoring}
\label{app:prompt}

The system instruction is:
\begin{quote}
\small
You review one step of a solution. You are given the problem and the solution
up to and including the step under review. Explain in a short paragraph whether
that final step is sound, naming the specific error if there is one. Then state
your verdict on its own final line as exactly ``Verdict: VALID'' or
``Verdict: INVALID.''
\end{quote}

The user message contains the problem, optional answer choices and source
material, the solution prefix through step $i$, and the instruction
\texttt{Review step i.} Training and generated scoring use the pinned model chat
template. Forced-verdict scoring uses the same problem and solution prefix but
appends the tokenized \texttt{Verdict:} marker directly. Generated scoring locates
that marker in token identifiers rather than re-encoding text, and decodes greedily
in BF16 with at most 320 new tokens and 4{,}000 characters per step.

Trained checkpoints use generated-rationale scoring. The model greedily writes a short
verification rationale followed by a \texttt{Verdict:} marker, and at that position we
normalize the complete-sequence likelihoods of \texttt{VALID} and \texttt{INVALID} to obtain
$p_{\mathrm{invalid}}$. Missing verdicts are not imputed, and selection requires at least 0.99
coverage in every source. The unadapted diagnostic instead appends \texttt{Verdict:} to the
question and solution prefix and evaluates the two verdict likelihoods without generating a
rationale. This forced-verdict protocol gives every model complete coverage on the same
15{,}301 validation steps. Because the score extraction and the model adaptation both differ,
we do not interpret the unadapted and trained cohorts as a causal before-and-after
comparison.

\FloatBarrier
\section{Incremental-information details}
\label{app:ig-details}

$A_{\mathrm{hazard}}$ is a ranking measure, so we complement it with a prediction test, \emph{incremental information gain} (IG). A structural baseline predicts the first error from the step index and the token length of the question and solution prefix, and we add the verifier score to it as a log-odds offset. IG is the held-out gain in Bernoulli log score from that offset, in bits per risk-set step, so it is positive when the verifier improves predictions beyond position and token count. We fit it once across sources (mixed-source IG) and separately within each source (source-controlled IG, summarized per observation and per source). IG measures a predictive gain, not a causal one.

The structural baseline is $\widehat{\pi}_{t,i}=\widehat{p}_{\mathrm{str}}(h_{t,i}=1\mid z_{t,i})$
with $z_{t,i}=(i,L_{t,i})$, where $L_{t,i}$ is the token length of the question and solution
prefix. The verifier enters as a log-odds offset on top of the frozen baseline,
$\widehat{p}_{t,i}=\sigma\bigl(\operatorname{logit}(\widehat{\pi}_{t,i})+q_\phi(s_{t,i})\bigr)$,
where $\sigma(v)=(1+e^{-v})^{-1}$ and the function class includes $q_\phi\equiv0$, which ignores the
verifier. With the Bernoulli log score $b(h,p)=h\ln p+(1-h)\ln(1-p)$, IG is the held-out gain
\begin{equation}
\mathrm{IG}=\frac{1}{|\mathcal{R}_{\mathrm{eval}}|\ln2}\sum_{(t,i)\in\mathcal{R}_{\mathrm{eval}}}\Bigl[b\bigl(h_{t,i},\widehat{p}_{t,i}\bigr)-b\bigl(h_{t,i},\widehat{\pi}_{t,i}\bigr)\Bigr]
\label{eq:information-gain}
\end{equation}
in bits per risk-set step.

Context length is measured with \texttt{cl100k\_base} from \texttt{tiktoken}
0.14.0 over the question and solution prefix through the current step. System
instructions, chat-template tokens, verifier rationales, verdicts, future
steps, and final trace length are excluded. The structural model contains an
unpenalized intercept, categorical absolute-index effects, and a natural cubic
spline of $\log(1+L_{t,i})$. Four knots are placed at fitting-fold percentiles
5, 35, 65, and 95, with linear tails; non-intercept coefficients receive an
$L_2$ penalty with $\lambda=1$. We clip $p_{\mathrm{invalid}}$ to
$[10^{-6},1-10^{-6}]$, transform and standardize its log odds using fitting-fold
statistics, and set $q_\phi(s_{t,i})=\gamma x_{t,i}$ with $\gamma\geq0$ and no
intercept. Five-fold cross-fitting is grouped by
$(\text{source},\text{question identity})$. IG equals conditional mutual information only if the fitted
models recover the true conditional distributions, so it does not by itself show that a gain comes from the
reasoning text.

\FloatBarrier
\section{Training data and configurations}
\label{app:training-details}

The normalized training collection contains 25{,}039 reasoning traces, 207{,}490 supervised
step examples and 11{,}226 question groups from the eight sources of
Section~\ref{sec:experimental-setup}, and Double Delta receives separately constructed process
supervision. The corpus contains two judge-generated supervision streams produced using fine
tuned configurations from the Qwen~\citep{qwenteam2026qwen36} and
DeepSeek~\citep{deepseekai2026deepseekv4} model families. Each record retains the judge
rationale, reasoning steps, local gold label, absorbing label and agent label. Judge
rationales are conditioned on the labels supplied by the original corpus, not on an absorbing
rewrite imposed for our evaluation intervention.

Each supervised example contains the question, any answer choices or source evidence, and the
solution prefix through the step under review. It excludes future solution steps and all
verifier rationales and verdicts from previous steps. Records are partitioned by
$(\text{source},\text{question identity})$, so alternative solutions to the same question
cannot cross splits. The complete labeled test partition used for the corpus audit contains
55{,}524 traces and 384{,}253 steps from seven sources. Model evaluation uses a fixed held-out
subset with at most 1{,}000 traces per source, which gives 5{,}389 traces, 40{,}475 steps and
1{,}427 question groups, and no question group is shared with training or validation within a
source.

Splitting by $(\text{source},\text{question identity})$ cannot separate a task that two corpora
share. We therefore compared the full task input, that is, the question, the answer options and
any source evidence, after normalizing whitespace, across all splits. Seven tasks appear both in
training and in the held-out set: five PRM800K problems that also appear in Qwen ProcessBench,
with 227 held-out traces, and two ActPRM problems that also appear in Math-Shepherd, with one
trace each. Exact matching gives only a lower bound on overlap. Three of these PRM800K problems
contribute 3{,}323 of the 19{,}094 best-of-2 pairs. Validation shares 8 tasks and 9 traces with
training, all PRM800K problems that also appear in Qwen ProcessBench, and none with the held-out
set; we did not repeat checkpoint selection or calibration without them.

Removing the 229 held-out traces while keeping every model and checkpoint fixed leaves 5{,}160
traces and changes no held-out conclusion that we can recompute.
Under absorbing labels 93.62\% of the pairs still
cross sources, the validation-fit source prior still exceeds Gemma, 0.9209 against 0.9145, and
every text-blind control still falls to exactly 0.5 under its restriction. The headline gives
Gemma 0.7708 and gpt-oss 0.7291, with a paired difference of $+0.0440$ $[0.0210,0.0654]$, and
every interval in Table~\ref{tab:wrong-calls} keeps its verdict. Best-of-2 then uses 124 problems
and 15{,}771 pairs. Gemma beats gpt-oss by $+0.0588$ $[0.0107,0.1062]$ and the relative-position
rule by $+0.1105$ $[0.0382,0.1727]$, per-source calibration still lifts gpt-oss's pooled AUROC
above Gemma's, and on PRM800K step AUROC still ranks the rule first while Gemma beats it at
best-of-2 by $+0.1570$ $[0.0381,0.2513]$. For the five unadapted models, pooled raw AUROC still
ranks the source prior first of eight scorers although every model beats it at best-of-2 by 0.12
to 0.25, and the headline still resolves Muse over GLM, $+0.0347$ $[0.0141,0.0567]$, where pooled
AUROC does not. Best-of-2 now resolves five of the ten model pairs, and pooled raw AUROC,
index-only and length-stratified $A_{\mathrm{hazard}}$ agree with it in sign on all ten.

The settings of each run are as follows.

Gemma and gpt-oss use LoRA rank 32, scaling parameter 64, dropout 0.05,
learning rate $2\times10^{-4}$, one-cycle cosine decay with warmup fraction
0.03, zero weight decay, microbatch size 2, gradient accumulation 4, two
distributed ranks, maximum sequence length 4{,}096, seed 1234, and 2{,}300
optimizer steps. Checkpoints are saved every 100 steps.

Qwen uses the same LoRA and learning-rate settings, microbatch size 8, gradient
accumulation 8, an 8{,}192-token microbatch ceiling, maximum sequence length
4{,}096, seed 1234, and 600 optimizer steps. Checkpoints are saved every 50
steps.

GLM uses the same LoRA and learning-rate settings, microbatch size 16, gradient
accumulation 8, an 8{,}192-token microbatch ceiling, maximum sequence length
4{,}096, 512-token loss chunks, seed 1234, and 1{,}493 optimizer steps.
Checkpoints are saved every 100 steps.

Muse uses the same LoRA and learning-rate settings, microbatch size 2, gradient
accumulation 4, maximum sequence length and padded microbatch budget 8{,}192,
256-token loss chunks, seed 1234, and 12{,}968 optimizer steps. Checkpoints are
saved every 200 steps.

Of the 86{,}916 training steps labeled incorrect, 72{,}818 (83.8\%) follow the first error of their trace and 14{,}098 are first errors, so the training objective mostly rewards recognizing that a solution has already gone wrong.

\FloatBarrier
\section{Checkpoint-selection details}
\label{app:selection}

All five trained models are selected by the same rule: maximize raw-label mean-macro AUROC on
a common source-balanced validation subset of 352 traces, subject to a coverage floor of 0.99
in every source. The nominal budget of 400 yields 352 traces because 44 are taken from each of
eight sources. An exact tie is resolved in favor of the earlier checkpoint. Selection uses
validation labels only, so held-out scores never enter the rule, and held-out intervals
condition on these fixed selections without including selection uncertainty.
Table~\ref{tab:selection} lists the result.

\begin{table}[htbp]
\caption{Every trained model is selected by raw-label mean-macro AUROC on the 352-trace
validation subset.}
\label{tab:selection}
\centering
\small
\begin{tabular}{lrrr}
\toprule
Model & Candidates & Selected step & Validation AUROC \\
\midrule
Qwen3.6-27B      & 12 & 350     & 0.8504 \\
Gemma 4 31B      & 23 & 1{,}600 & 0.8216 \\
gpt-oss-20b      & 23 & 2{,}200 & 0.7435 \\
Muse Glimmer 30B & 65 & 8{,}200 & 0.8395 \\
GLM-4.7-Flash    & 12 & 800     & 0.8166 \\
\bottomrule
\end{tabular}
\end{table}

\FloatBarrier
\section{Matched training trajectories}
\label{app:training-trajectories}

Table~\ref{tab:training-trajectories} gives the endpoints behind the changes
discussed in Section~\ref{sec:matched-training}.

\begin{table}[htbp]
\caption{The table gives the change from step 100 to step 2{,}300 in the matched runs on the
full 1{,}891-trace eight-source validation set, rather than on the 352-trace selection subset.
Pooled AUROC is given under both label conventions, because the two conventions disagree on
623 labels in 205 traces of this set. $A_{\mathrm{hazard}}$ needs no such split because it is
invariant to the rewrite.}
\label{tab:training-trajectories}
\centering
\small
\setlength{\tabcolsep}{3pt}
\begin{tabular}{lrrrrrrrrr}
\toprule
& \multicolumn{3}{c}{Pooled AUROC, raw}
& \multicolumn{3}{c}{Pooled AUROC, absorbing}
& \multicolumn{3}{c}{Global $A_{\mathrm{hazard}}$} \\
Model & First & Last & $\Delta$ & First & Last & $\Delta$ & First & Last & $\Delta$ \\
\midrule
Gemma 4 31B & 0.8271 & 0.9345 & +0.1074 & 0.8479 & 0.9370 & +0.0891 & 0.8296 & 0.8942 & +0.0646 \\
gpt-oss-20b & 0.8227 & 0.8720 & +0.0493 & 0.8440 & 0.8850 & +0.0410 & 0.8184 & 0.8253 & +0.0069 \\
\bottomrule
\end{tabular}
\end{table}

\FloatBarrier
\section{Full unadapted-model results}
\label{app:unadapted-full}

Table~\ref{tab:unadapted-full} is the complete raw and absorbing table as discussed in
Section~\ref{sec:text-blind-controls}, with the three text-blind controls included
beside the five models. Table~\ref{tab:paired-diagnostic} gives the two prespecified paired
comparisons quoted in Section~\ref{sec:model-rankings}.

\begin{table*}[htbp]
\caption{Forced-verdict results for the five unadapted models and the three text-blind
controls are computed on the same 15{,}301 validation steps. IG is in bits per risk-set step.
Bold marks the three columns in which a text-blind control, rather than a model,
ranks first of the eight entries.}
\label{tab:unadapted-full}
\centering
\scriptsize
\resizebox{\textwidth}{!}{%
\begin{tabular}{lrrrrrrrrr}
\toprule
Model & Pool abs. & Pool raw & Mean-macro abs. & Mean-macro raw
& Global $A_{\mathrm{hazard}}$ & Mean-macro $A_{\mathrm{hazard}}$
& Weighted-macro $A_{\mathrm{hazard}}$ & Mixed IG & Src.-ctrl. IG \\
\midrule
Qwen3.6-27B      & 0.7885 & 0.7653 & 0.7690 & 0.7618 & 0.8770 & 0.8082 & 0.8504 & 0.1369 & 0.0964 \\
Gemma 4 31B      & 0.7108 & 0.6806 & 0.7840 & 0.7768 & 0.8704 & 0.7987 & 0.8441 & 0.1109 & 0.0975 \\
Muse Glimmer 30B & 0.6887 & 0.6689 & 0.7725 & 0.7745 & 0.8214 & 0.7960 & 0.8057 & 0.0791 & 0.0601 \\
GLM-4.7-Flash    & 0.6978 & 0.6663 & 0.7649 & 0.7072 & 0.8067 & 0.7191 & 0.7453 & 0.0652 & 0.0374 \\
gpt-oss-20b      & 0.5301 & 0.5314 & 0.6268 & 0.5839 & 0.5993 & 0.6341 & 0.6162 & 0.0126 & 0.0091 \\
\midrule
Absolute index    & 0.7523 & 0.7534 & 0.7271 & 0.6644 & 0.5000 & 0.5000 & 0.5000 & 0.0000 & -0.0001 \\
Relative position & 0.6350 & 0.6368 & \textbf{0.7981} & 0.7409 & 0.6187 & 0.6498 & 0.6621 & 0.0012 & 0.0127 \\
Source prior      & \textbf{0.9261} & \textbf{0.8995} & 0.5000 & 0.5000 & 0.8221 & 0.5000 & 0.5000 & 0.0790 & 0.0000 \\
\bottomrule
\end{tabular}}
\end{table*}

\begin{table}[htbp]
\caption{We compare the two prespecified pairs of unadapted models on validation, with 95\% intervals from 2{,}000 source-stratified problem-group resamples. Weighted-macro $A_{\mathrm{hazard}}$ uses seven of the eight sources and the other rows all eight, so differences need not match Table~\ref{tab:unadapted-full}.}
\label{tab:paired-diagnostic}
\centering
\small
\setlength{\tabcolsep}{4pt}
\begin{tabular}{lll}
\toprule
Metric & Qwen $-$ Gemma & Muse $-$ GLM \\
\midrule
Raw pooled AUROC & $+0.0847$ $[0.0749, 0.0954]$ & $+0.0026$ $[-0.0109, 0.0165]$ \\
Global $A_{\mathrm{hazard}}$ & $+0.0067$ $[-0.0025, 0.0159]$ & $+0.0148$ $[0.0014, 0.0285]$ \\
Weighted-macro $A_{\mathrm{hazard}}$ & $+0.0058$ $[-0.0059, 0.0186]$ & $+0.0597$ $[0.0391, 0.0794]$ \\
Source-controlled IG & $-0.0010$ $[-0.0075, 0.0053]$ & $+0.0227$ $[0.0148, 0.0306]$ \\
\bottomrule
\end{tabular}
\end{table}

\FloatBarrier
\section{Additional held-out metrics}
\label{app:additional-results}

\FloatBarrier
\subsection{AUROC aggregation}
\label{app:heldout-auroc}

Table~\ref{tab:heldout-auroc} reports all three AUROC aggregations under both label
conventions for the five selected checkpoints. Every selected model covers more than 99.95\%
of the 40{,}475 held-out steps. Raw pooled AUROC exceeds raw mean-macro AUROC by
0.0963--0.1244 and raw weighted-macro AUROC by 0.0976--0.1119, while weighted- and mean-macro
AUROC differ by at most 0.0173, so cross-source comparisons explain most of the pooled gap.
Changing only 1{,}558 post-error labels also changes the ordering: Muse leads all three raw
AUROC summaries, whereas Gemma leads absorbing pooled and mean-macro AUROC.

For paired inference, Table~\ref{tab:heldout-primary} restricts all models to their 40{,}402
common finite scores. Muse's raw mean-macro lead over Qwen is 0.0083 with interval
$[-0.0029,0.0200]$. Qwen's weighted-macro $A_{\mathrm{hazard}}$ lead over Muse is 0.0049 with
interval $[-0.0098,0.0214]$, and its source-controlled macro-IG lead is 0.0112 bits with
interval $[-0.0032,0.0262]$, so none of these three leading pairwise differences is resolved.
In contrast, observation-weighted source-controlled IG favors Qwen by 0.0104 bits with interval
$[0.0024,0.0181]$, a comparison that depends on weighting observations rather than sources
equally.

\begin{table*}[htbp]
\caption{The table reports held-out AUROC under raw and absorbing labels. Mean-macro gives each
of the seven sources equal weight, and weighted-macro weights sources by their within-source pair
count.}
\label{tab:heldout-auroc}
\centering
\scriptsize
\resizebox{\textwidth}{!}{%
\begin{tabular}{lrrrrrrr}
\toprule
Model & Coverage & Raw pool & Raw weighted & Raw mean
& Abs. pool & Abs. weighted & Abs. mean \\
\midrule
Qwen3.6-27B      & 0.9996 & 0.9316 & 0.8301 & 0.8353 & 0.9116 & 0.8192 & 0.7840 \\
Gemma 4 31B      & 0.9997 & 0.9248 & 0.8195 & 0.8229 & 0.9151 & 0.8072 & 0.7958 \\
gpt-oss-20b      & 0.9996 & 0.8559 & 0.7440 & 0.7316 & 0.8528 & 0.7372 & 0.6640 \\
Muse Glimmer 30B & 0.9997 & 0.9478 & 0.8467 & 0.8442 & 0.8933 & 0.8192 & 0.7096 \\
GLM-4.7-Flash    & 0.9996 & 0.8822 & 0.7846 & 0.7673 & 0.8632 & 0.7953 & 0.7556 \\
\bottomrule
\end{tabular}}
\end{table*}

\begin{table}[htbp]
\caption{We compare the five trained verifiers on held-out data, with 95\% paired-bootstrap intervals on the 40{,}402 steps all of them scored. IG is in bits per risk-set step, and bold marks each column's best value.}
\label{tab:heldout-primary}
\centering
\small
\resizebox{\linewidth}{!}{%
\begin{tabular}{lccc}
\toprule
Model & Raw mean-macro AUROC & Weighted-macro $A_{\mathrm{hazard}}$ & Source-controlled macro IG \\
\midrule
Qwen3.6-27B & 0.8355 [0.8217, 0.8481] & \textbf{0.8385 [0.8207, 0.8549]} & \textbf{0.1426 [0.1248, 0.1619]} \\
Gemma 4 31B & 0.8230 [0.8088, 0.8348] & 0.7936 [0.7710, 0.8158] & 0.1037 [0.0879, 0.1210] \\
gpt-oss-20b & 0.7319 [0.7173, 0.7461] & 0.7320 [0.7111, 0.7518] & 0.0718 [0.0569, 0.0867] \\
Muse Glimmer 30B & \textbf{0.8438 [0.8317, 0.8552]} & 0.8337 [0.8142, 0.8501] & 0.1313 [0.1122, 0.1511] \\
GLM-4.7-Flash & 0.7672 [0.7537, 0.7801] & 0.7883 [0.7720, 0.8035] & 0.0911 [0.0782, 0.1045] \\
\bottomrule
\end{tabular}}
\end{table}

\FloatBarrier
\subsection{First-error and calibrated metrics}

Table~\ref{tab:heldout-hazard} gives the first-error estimands on each model's own score rows,
and Table~\ref{tab:frozen-calibrators} gives the frozen-calibrator results. Aggregation alone
is enough to move the winner. Global $A_{\mathrm{hazard}}$ is led by Muse at 0.9121,
mean-macro by Gemma at 0.7963 and weighted-macro by Qwen at 0.8381, so one set of scores names
three different best models, and the two source-aware aggregations among them disagree with
each other. Mean-macro $A_{\mathrm{hazard}}$ is especially sensitive to Double Delta, whose
held-out risk set contains 303 events and only four non-events. In 141 of 10{,}000 bootstrap
draws that source supplies no comparable pair, and dropping it moves the mean-macro lead from
Gemma to Qwen. We report the declared seven-source estimate and the six-source sensitivity
together.

\begin{table*}[htbp]
\caption{These held-out point estimates use each model's available score rows. Mean-macro
$A_{\mathrm{hazard}}$ includes all seven sources, and the sensitivity column excludes Double
Delta. Source-controlled IG is aggregated over six sources, both per observation and per
source.}
\label{tab:heldout-hazard}
\centering
\small
\resizebox{\textwidth}{!}{%
\begin{tabular}{lrrrrrr}
\toprule
Model & Global $A_{\mathrm{hazard}}$ & Mean-macro $A_{\mathrm{hazard}}$ & Mean-macro $A_{\mathrm{hazard}}$, sensitivity
& Weighted-macro $A_{\mathrm{hazard}}$ & Src.-ctrl. IG, weighted & Src.-ctrl. IG, macro \\
\midrule
Qwen3.6-27B      & 0.9076 & 0.7797 & 0.8419 & 0.8381 & 0.0765 & 0.1433 \\
Gemma 4 31B      & 0.8932 & 0.7963 & 0.8348 & 0.7925 & 0.0570 & 0.1049 \\
gpt-oss-20b      & 0.8152 & 0.7269 & 0.7466 & 0.7324 & 0.0392 & 0.0711 \\
Muse Glimmer 30B & 0.9121 & 0.7633 & 0.8238 & 0.8335 & 0.0660 & 0.1318 \\
GLM-4.7-Flash    & 0.8562 & 0.7160 & 0.7854 & 0.7881 & 0.0515 & 0.0904 \\
\bottomrule
\end{tabular}}
\end{table*}

\begin{table}[htbp]
\caption{We report mean-macro calibrated metrics on six sources. Calibrators are fit on
validation and frozen for held-out evaluation, and lower log loss is better.}
\label{tab:frozen-calibrators}
\centering
\small
\setlength{\tabcolsep}{3pt}
\begin{tabular}{lrrrr}
\toprule
& \multicolumn{2}{c}{Local raw target}
& \multicolumn{2}{c}{First-error target} \\
Model & Bal. acc. & Log loss & Bal. acc. & Log loss \\
\midrule
Qwen3.6-27B      & 0.7078 & 0.4613 & 0.6645 & 0.3819 \\
Gemma 4 31B      & 0.6621 & 0.4808 & 0.6200 & 0.4141 \\
gpt-oss-20b      & 0.6219 & 0.5484 & 0.5872 & 0.4630 \\
Muse Glimmer 30B & 0.7028 & 0.4551 & 0.6124 & 0.4050 \\
GLM-4.7-Flash    & 0.6660 & 0.5446 & 0.6156 & 0.4469 \\
\bottomrule
\end{tabular}
\end{table}

\FloatBarrier
\section{Uncertainty and resampling design}
\label{app:uncertainty}

Corpus-audit intervals resample complete traces. The two prespecified
unadapted-model comparisons use 2{,}000 paired, source-stratified resamples of
problem groups. For the five selected trained checkpoints we use 10{,}000 paired,
source-stratified problem-group resamples on the 40{,}402 held-out rows carrying a
finite score from every model, and the same resample is used for all models. The
matched-run comparisons of Section~\ref{sec:matched-training} use 2{,}000 draws of
the same design on the 1{,}891-trace validation set, and the endpoint-averaged
variant in Appendix~\ref{app:divergence} uses 400, which is fewer because each draw
recomputes every statistic for ten checkpoints rather than two. The other held-out
intervals also use 10{,}000 draws: the unadapted-model replication
(Table~\ref{tab:heldout-full}), the length-stratified intervals of
Section~\ref{sec:ablation}, best-of-2 accuracy, which resamples the 127 problems within
source, and Table~\ref{tab:wrong-calls}, on the 40{,}445 rows both trained verifiers
scored. Resampling whole
problem groups keeps alternative solutions to one question together, and stratifying
by source keeps the composition of every draw equal to the evaluation set.

Every verdict in this paper is read from an unadjusted 95\% percentile interval, and
we call a difference resolved only when that interval excludes zero. We apply no
multiplicity correction and report none. Each metric admits ten model pairs, so a
difference whose interval only just excludes zero should be read as nominal, and we
avoid resting any claim on one. Where a resample leaves a source with no comparable
event and non-event pair, the mean-macro estimators withhold the draw rather than
average over a smaller source set, and we report how often that happens. Double
Delta's four held-out non-events lie in 4 of its 62 problem groups, so a draw misses all
four with probability about $(1-4/62)^{62}\approx1.6\%$, in line with the 141 of 10{,}000
draws in which it supplies no comparable pair for the trained verifiers of
Table~\ref{tab:heldout-primary}.  All
models share one resample on their common rows, and withholding depends only on labels
and coverage, so the withheld draws are the same for every model; on validation, 100 of
the 2{,}000 matched-run draws are withheld. Global and weighted-macro
$A_{\mathrm{hazard}}$ never withhold a draw.

IG intervals resample the existing out-of-fold contributions without refitting the
nuisance models, so they describe sampling variation in the evaluation set and not
uncertainty in the fitted structural baseline. Calibrated-result intervals condition
on calibrators fit on validation and frozen before held-out evaluation.

\FloatBarrier
\section{Absorbing-label intervention by corpus}
\label{app:label-intervention}

Table~\ref{tab:label-intervention} gives the per-corpus effect of imposing
absorption on the text-blind relative-position baseline, holding each question,
trace, score, trace length and first-error location fixed. Under the dataset-native (raw)
labels its per-corpus AUROC ranges from 0.4900 to 0.8805, and under absorbing labels from
0.6370 to 0.9768. Already-absorbing sources do not change, the two sources with the highest
recovery rates show the largest increases, and the source with low but nonzero recovery moves
slightly the other way.

\begin{table}[htbp]
\caption{Imposing absorbing labels changes the per-corpus AUROC of the text-blind
relative-position baseline. Recovery is the percentage of traces whose labels return to correct
after an error.}
\label{tab:label-intervention}
\centering
\small
\setlength{\tabcolsep}{3pt}
\begin{tabular}{lrrrr}
\toprule
Corpus & Recovery & Raw & Absorbing & Change \\
\midrule
ActPRM            & 0.00\%  & 0.8481 & 0.8481 &  0.0000 \\
Double Delta      & 25.74\% & 0.6644 & 0.9768 & +0.3124 \\
Math-Shepherd     & 1.27\%  & 0.6372 & 0.6370 & -0.0001 \\
MMLU-Pro-CoT      & 0.00\%  & 0.7730 & 0.7730 &  0.0000 \\
PRM800K           & 0.00\%  & 0.8805 & 0.8805 &  0.0000 \\
PRM-Clinic        & 49.71\% & 0.4900 & 0.7148 & +0.2248 \\
Qwen ProcessBench & 0.00\% & 0.7425 & 0.7425 &  0.0000 \\
\bottomrule
\end{tabular}
\end{table}

\FloatBarrier
\section{Public-PRM comparison}
\label{app:public-prm}
A separate public-PRM comparison
evaluates Math-Shepherd 7B \citep{wang2024mathshepherd}, Qwen2.5-Math-PRM-7B
\citep{zhang2025lessons}, and Qwen2.5-Math-7B-PRM800K \citep{zheng2025processbench}
through their native scoring interfaces. The public PRMs retain their native readouts: tag-token probabilities for
Math-Shepherd and dedicated two-class heads for the Qwen PRMs. Their comparison
is reported separately from both the forced-verdict diagnostic and the trained
generated-rationale evaluation.

This comparison is a separate diagnostic and is computed on the eight-source
validation set of Section~\ref{sec:experimental-setup}, not on the held-out set used
elsewhere in Section~\ref{sec:results}. It is restricted to the 3{,}973 steps of
PRM800K, Math-Shepherd and Qwen ProcessBench scored by every system, and it compares
the retained public PRMs with our Gemma and gpt-oss verifiers and two text-blind
controls.

\begin{table}[htbp]
\caption{Rankings on the common mathematics subset depend on the metric. Superscripts give
the rank among the seven retained entries in each column.}
\label{tab:public-prm-rankings}
\centering
\small
\setlength{\tabcolsep}{3pt}
\begin{tabular}{llrr}
\toprule
Type & Scorer & Pooled AUROC & $A_{\mathrm{hazard}}$ \\
\midrule
Ours & Gemma 4 31B
& $0.9139^{(1)}$ & $0.9248^{(1)}$ \\
Ours & gpt-oss-20b
& $0.8375^{(2)}$ & $0.8445^{(2)}$ \\
Public PRM & Qwen2.5-Math-PRM-7B
& $0.7018^{(3)}$ & $0.6398^{(4)}$ \\
Control & Relative position
& $0.6633^{(4)}$ & $0.6328^{(5)}$ \\
Public PRM & Math-Shepherd 7B
& $0.6614^{(5)}$ & $0.7303^{(3)}$ \\
Control & Absolute index
& $0.5590^{(6)}$ & $0.5000^{(6)}$ \\
Public PRM & Qwen2.5-Math-7B-PRM800K
& $0.4353^{(7)}$ & $0.3952^{(7)}$ \\
\bottomrule
\end{tabular}
\end{table}

On the 3{,}973 steps of the three mathematics sources scored by every system,
pooled AUROC and $A_{\mathrm{hazard}}$ disagree on three of seven entries (Table~\ref{tab:public-prm-rankings}), with
Kendall's $\tau=0.810$ between the two orderings. Math-Shepherd 7B moves from fifth
under pooled AUROC, where it sits below the relative-position control at 0.6614
against 0.6633, to third under $A_{\mathrm{hazard}}$, above both Qwen public PRMs. The subset has only 24 pairs of a clean and a flawed solution in 20 problems, too few for the downstream test of Section~\ref{sec:decisions}. The table is not
an unbiased leaderboard, for three reasons that pull in opposite directions. Our two
models were fine-tuned on traces drawn from these mathematical sources. Two of the
three public systems were also trained on corpora represented here, since
Math-Shepherd 7B is trained on Math-Shepherd data and Qwen2.5-Math-7B-PRM800K on
PRM800K, so the subset is not neutral ground for them either. Finally the
$A_{\mathrm{hazard}}$ column is the global variant, which
Section~\ref{sec:pair-budget} shows still admits cross-source comparisons;
with only three sources present the source-aware variant is the statistic our own
argument prefers, and we did not recompute it for the public systems under their
native readouts. The comparison should therefore be read as evidence that the
ordering depends on the metric, and not as a measurement of which verifier is
better.

\FloatBarrier
\section{Estimand ablation}
\label{app:ablation}

The grid and the pair budget below use the 5{,}389-trace, 40{,}475-step held-out set;
the criterion-validity subsection instead uses the 1{,}891-trace validation set,
because only there do 46 checkpoints exist. The ablation covers Gemma and gpt-oss and
not the other three trained verifiers,
because the grid, the pair budget and the length-stratified variant all require
per-step scores, and only those two runs retained them. This is a coverage limit
rather than a selection: the two were fixed by which artifacts survived, not by
their results, and the pair shares in Appendix~\ref{app:pair-budget} are
properties of the evaluation set up to coverage and so describe all five.
Where a per-source figure was recoverable for a third model we report it, as in the
Qwen values in Appendix~\ref{app:length-strata}.

\FloatBarrier
\subsection{Computation design}
\label{app:computational-design}

Every table in this appendix comes from one procedure that
needs only array operations on a CPU, and the following steps suffice to re-implement it.
\begin{enumerate}
\item \emph{Inputs.} Each trace $t$ carries an identifier, its source $d_t$, its problem group
and its native labels $c_{t,0},\ldots,c_{t,T_t-1}$. Each scorer assigns a score $s_{t,i}$ to the
steps it scored, larger meaning stronger evidence of error ($P(\texttt{INVALID})$ for the
verifiers). Unscored steps are dropped.
\item \emph{Labels and populations.} Compute $f_t$ and $a_{t,i}$ by
equations~\eqref{eq:first-error} and~\eqref{eq:absorbing-label}, and the event
$h_{t,i}=\mathbbm{1}[i=f_t]$. The all-steps population keeps every scored step, with
$c_{t,i}=0$ (raw) or $a_{t,i}=0$ (absorbing) as the positive class. The risk-set population
keeps the scored steps with $i\le f_t$, with $h_{t,i}=1$ as the positive class.
\item \emph{Pair engine.} One routine receives the rows of a population, their classes, a
stratum for each row and a weight $w$ for each row, which is 1 for point estimates. For every
stratum it returns $U=\sum_{u}\sum_{v}w_uw_v\,\psi(s_u,s_v)$ over its positive rows $u$ and
negative rows $v$, and the pair mass $P=\sum_{u}\sum_{v}w_uw_v$. Sorting the rows by stratum and
score, grouping tied scores and accumulating the negative weight below each group gives both
sums in $O(n\log n)$ time.
\item \emph{Strata and aggregation.} A row's stratum combines the requested factors among
source, exact index $i$ and trace length $T_t$. A pooled estimate leaves source out of the
stratum and returns $\sum U/\sum P$. A weighted-macro estimate puts source in the stratum and
returns $\sum U/\sum P$ over all strata. A mean-macro estimate puts source in the stratum and
averages the per-source ratios $U_d/P_d$ with equal weight, and it is undefined when some source
has $P_d=0$.
\item \emph{Estimands.} The three AUROC forms use the all-steps population without index
strata. Global, mean-macro and weighted-macro $A_{\mathrm{hazard}}$ use the risk set with
exact-index strata, and the headline adds length strata to the weighted-macro form.
Table~\ref{tab:ablation-grid} crosses the three label choices (raw and absorbing on all steps,
first error on the risk set) with index strata (exact or none) and the three aggregations, and
Table~\ref{tab:ablation-path} adds the restrictions one at a time in the order listed there.
\item \emph{Pair budget.} Run the engine with strata (source, index), (source) and none. The
first run gives the sums of $S$ in equation~\eqref{eq:pair-budget}, the second minus the first
gives $D$, and the third minus the second gives $X$. Recombining the three buckets must return
pooled AUROC exactly.
\item \emph{Text-blind controls.} Relative position scores $i/T_t$ and the absolute-index
control scores $i$. The source prior gives every step of source $d$ the fraction of that
source's traces with $f_t<T_t$. The grid, the path and the pair budget fit it on the evaluated
traces, and the deployable version of Appendix~\ref{app:source-prior} fits it on validation
and applies it unchanged. The ceiling for any scorer that is constant within each source scores
source $d$ by its share of steps with $a_{t,i}=0$.
\item \emph{Trace readouts.} Traces without a scored step are skipped, and unscored steps count
as the lowest scores. Localization is the share of erroneous traces whose earliest
highest-scoring step is $f_t$, reported with the share whose earliest highest-scoring step
comes after $f_t$. The ProcessBench-style readout predicts the first step scored above 0.5 as
the error. It is correct on an erroneous trace when that step is $f_t$ and on a clean trace
when no step exceeds 0.5, and we report both accuracies and their harmonic mean. Trace
selection is the AUROC of each trace's maximum step score, erroneous against clean traces,
pooled over sources.
\item \emph{Matched runs.} A change is the value at step 2{,}300 minus the value at step 100,
and an endpoint average subtracts the mean over the first five checkpoints from the mean over
the last five. Criterion validity is the Spearman correlation, with average ranks for ties,
between each estimand and each readout over the 46 checkpoints, pooled and within each run.
\item \emph{Uncertainty.} As in Appendix~\ref{app:uncertainty}, each draw resamples every
source's problem groups with replacement, gives each trace its group's multiplicity as its
weight, and weights each pair by the product of its two row weights. One seeded generator
supplies 2{,}000 draws for the changes from step 100 to step 2{,}300 and then 400 for the
endpoint averages. Both endpoints of a change share each draw, so changes are paired.
Intervals are the 2.5th and 97.5th percentiles, and mean-macro draws in which a source
has no comparable pair are withheld and counted.
\item \emph{Self-test.} Before any table, the procedure checks exact identities on 600
synthetic traces with four sources, 2 to 14 steps and an error at a uniformly drawn step in
60\% of traces. To within $10^{-12}$, the absolute-index control receives 0.5 under all three
aggregations of $A_{\mathrm{hazard}}$, a scorer equal to a source constant plus $10i$ receives
0.5 under both source-aware aggregations, relative position and a second function of source,
index and length receive 0.5 once length strata are added, the first-error oracle
$\mathbbm{1}[i=f_t]$ receives 1.0 under all three aggregations, and
equation~\eqref{eq:pair-budget} recombines exactly for random scores.
\end{enumerate}
These identities cover the invariance claims of Sections~\ref{sec:index-stratified-auc}
and~\ref{sec:source-aggregation}. They hold exactly rather than empirically, which is the sense
in which the estimand recovers a known truth that pooled AUROC does not.

\FloatBarrier
\subsection{Complete estimand grid}
\label{app:ablation-grid}

Table~\ref{tab:ablation-grid} is the full factorial behind the cumulative path of
Table~\ref{tab:ablation-path}, so any ordering of the four restrictions can be read
off rather than inferred.

\begin{table*}[htbp]
\caption{The table lists every combination of label convention, step population, index
stratification and source aggregation. The first-error label is defined only on the risk set. The row with first-error labels, exact-index strata and weighted aggregation is the index-only form of $A_{\mathrm{hazard}}$, to which the headline adds length strata (Table~\ref{tab:ablation-path}).}
\label{tab:ablation-grid}
\centering
\small
\resizebox{\textwidth}{!}{%
\begin{tabular}{llllrrrrr}
\toprule
Label & Population & Index & Source & Gemma 4 31B & gpt-oss-20b & Source prior & Relative position & Absolute index \\
\midrule
Raw & all steps & exact & mean & 0.8142 & 0.7148 & 0.5000 & 0.7084 & 0.5000 \\
Raw & all steps & exact & pooled & 0.9085 & 0.8356 & 0.8878 & 0.5624 & 0.5000 \\
Raw & all steps & exact & weighted & 0.7715 & 0.7023 & 0.5000 & 0.6451 & 0.5000 \\
Raw & all steps & none & mean & 0.8229 & 0.7316 & 0.5000 & 0.7494 & 0.6520 \\
Raw & all steps & none & pooled & 0.9248 & 0.8559 & 0.8952 & 0.6126 & 0.6270 \\
Raw & all steps & none & weighted & 0.8195 & 0.7440 & 0.5000 & 0.7621 & 0.6936 \\
\midrule
Absorbing & all steps & exact & mean & 0.7848 & 0.7099 & 0.5000 & 0.6967 & 0.5000 \\
Absorbing & all steps & exact & pooled & 0.8958 & 0.8336 & 0.9114 & 0.5809 & 0.5000 \\
Absorbing & all steps & exact & weighted & 0.7679 & 0.6947 & 0.5000 & 0.6447 & 0.5000 \\
Absorbing & all steps & none & mean & 0.7958 & 0.6640 & 0.5000 & 0.8303 & 0.7389 \\
Absorbing & all steps & none & pooled & 0.9151 & 0.8528 & 0.9140 & 0.6208 & 0.6146 \\
Absorbing & all steps & none & weighted & 0.8072 & 0.7372 & 0.5000 & 0.8052 & 0.7384 \\
\midrule
First error & risk set & exact & mean & 0.7963 & 0.7269 & 0.5000 & 0.6803 & 0.5000 \\
First error & risk set & exact & pooled & 0.8932 & 0.8152 & 0.8340 & 0.6758 & 0.5000 \\
First error & risk set & exact & weighted & 0.7925 & 0.7324 & 0.5000 & 0.6650 & 0.5000 \\
First error & risk set & none & mean & 0.7950 & 0.7293 & 0.5000 & 0.6682 & 0.5697 \\
First error & risk set & none & pooled & 0.8754 & 0.8066 & 0.8130 & 0.4964 & 0.3603 \\
First error & risk set & none & weighted & 0.8350 & 0.7590 & 0.5000 & 0.7708 & 0.6209 \\
\bottomrule
\end{tabular}}
\end{table*}

\FloatBarrier
\subsection{Pair-budget decomposition}
\label{app:pair-budget}

Table~\ref{tab:pair-budget} gives equation~\eqref{eq:pair-budget} bucket by bucket
under all three label and population choices. Under absorbing labels the source prior reaches
$A_X=0.9412$ while receiving exactly 0.5 in both $S$ and $D$, so its pooled absorbing AUROC is
0.9140 against Gemma's 0.9151, which is 99.7\% of Gemma's above-chance discrimination, and it
exceeds gpt-oss at 0.8528. Deleting any one source leaves the $S$ share between 0.53\% and
1.08\%, and deleting any one of Math-Shepherd, MMLU-Pro-CoT or Qwen ProcessBench makes the prior
outrank Gemma outright. The same accounting on the independent eight-source validation set puts
1{,}078{,}795 of the 1{,}189{,}004 comparisons that global $A_{\mathrm{hazard}}$ makes, or
90.7\%, across sources, so the pattern is a property of multi-source evaluation rather than of
one split.

\begin{table*}[htbp]
\caption{Pooled AUROC decomposes exactly by pair type, as in
equation~\eqref{eq:pair-budget}. Counts and shares are over the rows Gemma scored,
which is 99.97\% of the set, so they are properties of the evaluation set up to
coverage rather than of any scorer. The three bucket values recombine to the pooled
value in the last row of each block to within $10^{-9}$.}
\label{tab:pair-budget}
\centering
\small
\resizebox{\textwidth}{!}{%
\begin{tabular}{lrrrrrr}
\toprule
Pair bucket & Share & Gemma 4 31B & gpt-oss-20b & Source prior & Relative position & Absolute index \\
\midrule
\multicolumn{7}{l}{\emph{Raw labels, all steps, 350{,}264{,}872 pairs}} \\
same source, same index & 0.64\% & 0.7715 & 0.7023 & 0.5000 & 0.6451 & 0.5000 \\
same source, other index & 6.27\% & 0.8244 & 0.7483 & 0.5000 & 0.7740 & 0.7134 \\
different source & 93.08\% & 0.9327 & 0.8643 & 0.9245 & 0.6015 & 0.6221 \\
\emph{pooled} & 100\% & 0.9248 & 0.8559 & 0.8952 & 0.6126 & 0.6270 \\
\midrule
\multicolumn{7}{l}{\emph{Absorbing labels, all steps, 371{,}765{,}485 pairs}} \\
same source, same index & 0.59\% & 0.7679 & 0.6947 & 0.5000 & 0.6447 & 0.5000 \\
same source, other index & 5.58\% & 0.8113 & 0.7417 & 0.5000 & 0.8221 & 0.7635 \\
different source & 93.84\% & 0.9222 & 0.8604 & 0.9412 & 0.6086 & 0.6064 \\
\emph{pooled} & 100\% & 0.9151 & 0.8528 & 0.9140 & 0.6208 & 0.6146 \\
\midrule
\multicolumn{7}{l}{\emph{First-error labels, risk set, 83{,}393{,}548 pairs}} \\
same source, same index & 1.56\% & 0.7925 & 0.7324 & 0.5000 & 0.6650 & 0.5000 \\
same source, other index & 10.96\% & 0.8411 & 0.7628 & 0.5000 & 0.7858 & 0.6381 \\
different source & 87.48\% & 0.8811 & 0.8134 & 0.8578 & 0.4571 & 0.3230 \\
\emph{pooled} & 100\% & 0.8754 & 0.8066 & 0.8130 & 0.4964 & 0.3603 \\
\bottomrule
\end{tabular}}
\end{table*}

\FloatBarrier
\subsection{Length strata on ActPRM and PRM800K}
\label{app:length-strata}

ActPRM and PRM800K stop annotating at the first error for every erroneous trace, so there the
event is always the last retained step and relative position nearly identifies it. Under
index-only $A_{\mathrm{hazard}}$ that control reaches 0.9674 on ActPRM and 0.9649 on PRM800K,
above Gemma at 0.8837 and 0.8458, gpt-oss at 0.7492 and 0.7634, and Qwen at 0.8514 and
0.7487. On the two largest sources in the evaluation set, reading no text therefore beats every
verifier we can measure. Adding length strata returns the control to exactly 0.5000 in every
source while Gemma holds 0.8493 and 0.8147. In these two corpora, every length-stratified
comparison pits the last retained step of a flawed solution, which is its first error, against the
last step of a clean solution of the same length. The guarantee covers functions of source, index
and length only, so a textual cue that separates these two kinds of step, such as whether a step
states a final answer, is not removed.
The same holds for any closeness-to-end rule: flagging only the final step, or scoring each step
by how few steps remain, reaches 0.6386 and 0.6918 under weighted-macro $A_{\mathrm{hazard}}$
and exactly 0.5000 in every source with length strata. The cost is efficiency. Comparable pairs
fall from 1{,}300{,}848 to 194{,}780, and over 10{,}000 resamples Gemma's interval widens from
$[0.7694,0.8149]$ to $[0.7411,0.8001]$, yet its paired lead over gpt-oss, on the steps both verifiers scored, stays resolved at
$+0.0442$ $[0.0218,0.0654]$. The loss of pairs is not a loss of events: of the 3{,}164 first errors
in Gemma's rows, 3{,}156 have at least one comparison under index strata and 2{,}837, or 89.7\%,
under length strata. Like the index-only form, the headline weights sources by their comparable
pairs. Math-Shepherd supplies 38.3\% of its pairs, PRM-Clinic 33.6\%, MMLU-Pro-CoT 16.0\%,
ActPRM 5.9\%, PRM800K 5.5\% and the other two sources less than 1\% each, whereas PRM800K
supplies 63.4\% of the best-of-2 pairs, so the two criteria weight the sources differently.

\FloatBarrier
\subsection{The matched-run divergence in detail}
\label{app:divergence}

Table~\ref{tab:matched-main} collects the changes discussed in Section~\ref{sec:matched-training}.
The text below gives the intervals of the five-checkpoint averages, and
Table~\ref{tab:trajectory-divergence} gives those of the endpoint changes.

\begin{table}[htbp]
\caption{Each entry is a change over training on the 1{,}891-trace validation set. The middle column compares the average of the first five checkpoints with that of the last five, and an asterisk marks a 95\% interval that excludes zero.}
\label{tab:matched-main}
\centering
\small
\setlength{\tabcolsep}{3pt}
\begin{tabular}{lrrr}
\toprule
& \multicolumn{2}{c}{Gemma 4 31B} & gpt-oss-20b \\
\cmidrule(lr){2-3}\cmidrule(lr){4-4}
Statistic & Step 100 to 2{,}300 & First five to last five & Step 100 to 2{,}300 \\
\midrule
Pooled AUROC, raw labels & $+0.1074^{*}$ & $+0.0708^{*}$ & $+0.0493^{*}$ \\
Weighted-macro $A_{\mathrm{hazard}}$ & $+0.0267^{*}$ & $+0.0363^{*}$ & $+0.0149$ \\
Length-stratified $A_{\mathrm{hazard}}$ & $+0.0124$ & $+0.0262^{*}$ & $+0.0342$ \\
\midrule
Localization accuracy & $-0.0755^{*}$ & $-0.0335^{*}$ & $-0.0109$ \\
ProcessBench-style, erroneous traces & $+0.0136$ & $+0.0273^{*}$ & $+0.0327^{*}$ \\
\bottomrule
\end{tabular}
\end{table}

Neither ties nor saturation explains Gemma's localization loss. Over its erroneous validation traces the argmax is tied for 0.5\% of traces at step 100 and 0.0\% at step 2{,}300, and the maximum exceeds 0.999 for 86.5\% at step 100 and 49.3\% at step 2{,}300. The later checkpoint is both less saturated and less often tied, and still localizes worse.

Comparing two endpoints could manufacture the result, because step 100 is Gemma's single most favorable localization checkpoint at 0.4345 against roughly 0.355 over
the rest of the run. Averaging each statistic over the first five and the last five
scored checkpoints instead, with 400 resamples of the same design, pooled raw AUROC
rises by 0.0708 with interval $[0.0664,0.0750]$, weighted-macro
$A_{\mathrm{hazard}}$ by 0.0363 with interval $[0.0212,0.0508]$, the
ProcessBench-style harmonic mean is flat at $-0.0049$ with interval
$[-0.0208,0.0115]$, and localization falls by 0.0335 with interval
$[-0.0532,-0.0142]$. The flat harmonic mean is cancellation rather than absence of
movement: erroneous-trace accuracy rises from 0.5364 to 0.5636, a gain of 0.0273 with
interval $[0.0077,0.0485]$, while clean-trace accuracy falls from 0.7393 to 0.6779, a loss of 0.0614. The two first-error readouts therefore disagree in sign on the same checkpoints, and we report both rather than the one that suits the argument. The divergence
attenuates by roughly half and remains two resolved intervals of opposite sign,
which is why Section~\ref{sec:matched-training} reports the averaged figure beside the endpoint change.

The length-stratified headline, computed on a second set of 400 resamples of the same design, rises from
0.7226 to 0.7488, a gain of 0.0262 with interval $[0.0048,0.0506]$. Over the same
resamples mean-macro AUROC rises by 0.0838 $[0.0747,0.0929]$, global
$A_{\mathrm{hazard}}$ by 0.0760 $[0.0647,0.0862]$ and mean-macro $A_{\mathrm{hazard}}$ by
0.0583 $[0.0279,0.0816]$, the last withholding 24 of the 400 draws, so all six ranking
estimands rise with intervals excluding zero, the headline narrowly. Between the
endpoints alone it changes by $+0.0124$ $[-0.0180,0.0407]$ for Gemma and $+0.0342$
$[-0.0058,0.0736]$ for gpt-oss (Table~\ref{tab:trajectory-divergence}). Applied to gpt-oss, the
same 400 resamples give averaged gains of 0.0403 $[0.0133,0.0631]$ in the headline and
0.0253 $[0.0038,0.0452]$ in localization, which therefore rises for gpt-oss while it
falls for Gemma.

Table~\ref{tab:readout-robustness} varies the localization readout. Every argmax-type
readout declines, at the endpoints and averaged, while readouts that take the first step
above a threshold move the other way at every threshold, the cancellation behind the
flat harmonic mean above.

\begin{table}[htbp]
\caption{The table gives the change in Gemma's first-error accuracy on erroneous validation
traces under alternative readouts, on these resamples (2{,}000 between the endpoints, 400
for the five-checkpoint averages). Within $\pm1$ step: the argmax counts as correct if it
lies within one step of the first error. The earliest-tie and above-0.5 rows repeat
quantities of Table~\ref{tab:trajectory-divergence} and the text above with a second set of resamples of the same design, which the headline rows also use, so their interval endpoints differ from those by at most 0.004.}
\label{tab:readout-robustness}
\centering
\small
\setlength{\tabcolsep}{3pt}
\begin{tabular}{lrr}
\toprule
Readout & Step 100 to 2{,}300 & First five to last five \\
\midrule
Argmax, earliest tie (Sec.~\ref{sec:matched-training}) & $-0.0755$ [$-0.1066$, $-0.0443$] & $-0.0335$ [$-0.0569$, $-0.0141$] \\
Argmax, latest tie & $-0.0745$ [$-0.1065$, $-0.0440$] & $-0.0333$ [$-0.0569$, $-0.0141$] \\
Argmax within $\pm1$ step & $-0.1091$ [$-0.1359$, $-0.0815$] & $-0.0398$ [$-0.0581$, $-0.0224$] \\
First step above 0.3 & $+0.0136$ [$-0.0137$, 0.0403] & $+0.0271$ [0.0053, 0.0474] \\
First step above 0.5 & $+0.0136$ [$-0.0137$, 0.0403] & $+0.0273$ [0.0055, 0.0476] \\
First step above 0.7 & $+0.0136$ [$-0.0137$, 0.0403] & $+0.0265$ [0.0049, 0.0468] \\
First step above 0.9 & $+0.0118$ [$-0.0154$, 0.0386] & $+0.0256$ [0.0040, 0.0459] \\
\bottomrule
\end{tabular}
\end{table}

No ranking estimand contradicts pooled AUROC for gpt-oss, including the source-aware ones. What
contradicts it for Gemma is the localization readout, and the source-aware variants matter
because they show how much of the pooled gain was nuisance before that contradiction appears.

Qwen's 600-step run is an additional run rather than a member of the matched pair. On
the same eight-source validation set its mean-macro raw AUROC rises from 0.7904 at
step 50 to 0.8290 at step 600, a gain of 0.0386, and its weighted-macro
$A_{\mathrm{hazard}}$ from 0.8145 to 0.8242, a gain of 0.0096. The attenuation therefore
replicates in a third family: Qwen's mean-macro AUROC gain is 4.0 times its weighted-macro
$A_{\mathrm{hazard}}$ gain, against 3.8 for Gemma and 2.6 for gpt-oss, so in all three most of
the apparent gain lives in comparisons the first-error estimand declines to make. Per-step scores for
that run were not retained, so its localization cannot be computed. The full trajectory table for the matched pair is in Appendix~\ref{app:training-trajectories}, and it is separate from final checkpoint selection.

\FloatBarrier
\subsection{Matched-run divergence by estimand}
\label{app:divergence-estimand}

Table~\ref{tab:trajectory-divergence} is the full version of the ladder quoted in
Section~\ref{sec:matched-training}. For Gemma every ranking estimand agrees that the run
improved, but the size of the improvement falls by a factor of four as nuisance is removed, from
$+0.1074$ under pooled AUROC to $+0.1011$ under mean-macro AUROC, $+0.0646$ under global
$A_{\mathrm{hazard}}$ and $+0.0267$ under weighted-macro $A_{\mathrm{hazard}}$. The sign changes
only when the target changes from ranking steps to naming one, and the thresholded readout is
flat at $-0.0036$.

\begin{table}[htbp]
\caption{The table gives the change from step 100 to step 2{,}300 in the matched runs on the
eight-source validation set, with 95\% intervals from 2{,}000 source-stratified problem-group
resamples. The upper block is ordered by how much nuisance the estimand admits, and its last
row, the headline, uses a second set of 2,000 resamples of the same design.}
\label{tab:trajectory-divergence}
\centering
\small
\setlength{\tabcolsep}{3pt}
\begin{tabular}{lrr}
\toprule
Statistic & Gemma 4 31B & gpt-oss-20b \\
\midrule
Pooled AUROC, raw & $+0.1074$ [0.0999, 0.1147] & $+0.0493$ [0.0419, 0.0572] \\
Mean-macro AUROC, raw & $+0.1011$ [0.0884, 0.1136] & $+0.0391$ [0.0234, 0.0545] \\
Global $A_{\mathrm{hazard}}$ & $+0.0646$ [0.0510, 0.0790] & $+0.0069$ [$-0.0084$, 0.0226] \\
Weighted-macro $A_{\mathrm{hazard}}$ & $+0.0267$ [0.0072, 0.0466] & $+0.0149$ [$-0.0105$, 0.0408] \\
Mean-macro $A_{\mathrm{hazard}}$ & $+0.0204$ [$-0.0031$, 0.0418] & $-0.0229$ [$-0.0813$, 0.0195] \\
Length-stratified $A_{\mathrm{hazard}}$ & $+0.0124$ [$-0.0180$, 0.0407] & $+0.0342$ [$-0.0058$, 0.0736] \\
\midrule
Trace selection AUROC & $+0.0673$ [0.0497, 0.0850] & $+0.0563$ [0.0348, 0.0792] \\
ProcessBench, harmonic mean & $-0.0036$ [$-0.0242$, 0.0162] & $+0.0242$ [0.0003, 0.0470] \\
ProcessBench, erroneous only & $+0.0136$ [$-0.0124$, 0.0399] & $+0.0327$ [0.0045, 0.0612] \\
First-error localization & $-0.0755$ [$-0.1060$, $-0.0443$] & $-0.0109$ [$-0.0462$, 0.0226] \\
\bottomrule
\end{tabular}
\end{table}

\FloatBarrier
\subsection{Criterion validity across 46 checkpoints}
\label{app:criterion-validity}

Each estimand is computed for all 23 Gemma and 23 gpt-oss checkpoints of the
matched runs on the 1{,}891-trace validation set, then rank correlated with
three downstream readouts (Table~\ref{tab:criterion-validity}). Localization accuracy is the earliest argmax over
the whole trace; the ProcessBench-style figure applies that benchmark's own
readout to our scores at a fixed 0.5 threshold; trace selection scores a trace
by its maximum step score. Adjacent checkpoints are correlated, so the
effective sample is smaller than 46 and these coefficients are descriptive rather
than tests.

\begin{table*}[htbp]
\caption{Each entry is the Spearman rank correlation between an estimand and a downstream
readout, over all 46 matched-run checkpoints or within one family.}
\label{tab:criterion-validity}
\centering
\small
\resizebox{\textwidth}{!}{%
\begin{tabular}{lrrrrrrrrr}
\toprule
 & \multicolumn{3}{c}{ProcessBench-style} & \multicolumn{3}{c}{Localization} & \multicolumn{3}{c}{Trace selection} \\
Estimand & All & Gemma & gpt-oss & All & Gemma & gpt-oss & All & Gemma & gpt-oss \\
\midrule
Pooled raw AUROC & +0.648 & +0.039 & +0.573 & -0.629 & -0.264 & -0.313 & +0.919 & +0.907 & +0.703 \\
Pooled absorbing AUROC & +0.568 & +0.026 & +0.484 & -0.625 & -0.177 & -0.316 & +0.906 & +0.875 & +0.713 \\
Mean-macro raw AUROC & +0.646 & +0.005 & +0.292 & -0.496 & -0.048 & -0.088 & +0.908 & +0.891 & +0.594 \\
Weighted-macro raw AUROC & +0.518 & -0.041 & +0.307 & -0.566 & -0.239 & -0.227 & +0.854 & +0.859 & +0.508 \\
Global $A_{\mathrm{hazard}}$ & +0.443 & -0.027 & +0.145 & -0.334 & +0.075 & -0.030 & +0.791 & +0.864 & +0.492 \\
Mean-macro $A_{\mathrm{hazard}}$ & +0.624 & +0.080 & -0.052 & -0.414 & +0.009 & +0.129 & +0.814 & +0.708 & +0.271 \\
Weighted-macro $A_{\mathrm{hazard}}$ & +0.681 & +0.148 & +0.060 & -0.461 & +0.058 & +0.053 & +0.883 & +0.834 & +0.397 \\
Length-stratified $A_{\mathrm{hazard}}$ & +0.634 & +0.258 & +0.197 & -0.288 & +0.305 & +0.185 & +0.805 & +0.703 & +0.498 \\
\bottomrule
\end{tabular}}
\end{table*}

The table should be read as three separate questions, and it does not say that one
estimand dominates. Against the ProcessBench-style readout, which is the closest
published analogue of the task $A_{\mathrm{hazard}}$ targets, weighted-macro
$A_{\mathrm{hazard}}$ has the highest coefficient at $+0.681$, pooled raw AUROC
$+0.648$ and the headline $+0.634$. Against trace selection the order reverses, pooled raw AUROC reaching
$+0.919$ against $+0.883$, with the headline at $+0.805$. That reversal is what this paper predicts rather than a
problem for it: trace selection asks whether a whole trace contains an error, which is
close to the prefix-validity target pooled AUROC measures, while the ProcessBench-style
readout asks which step broke. An evaluation should use the estimand matching its
target, and neither number licenses using one statistic for both.

Every estimand is
negatively correlated with localization accuracy, from pooled raw AUROC at $-0.629$ to
global $A_{\mathrm{hazard}}$ at $-0.334$ and the length-stratified headline, in the last row,
at $-0.288$. Within each family the headline has the largest correlation with localization,
$+0.305$ for Gemma and $+0.185$ for gpt-oss. We do not read this as
evidence that $A_{\mathrm{hazard}}$ predicts localization, because it does not.
Across these 46 checkpoints, higher scores on every rank statistic we compute go with
worse argmax localization, which is the same phenomenon
Section~\ref{sec:matched-training} isolates on the matched run.

\FloatBarrier
\subsection{Source-prior fitted values}
\label{app:source-prior}

The deployable source prior is fit in three steps: for each source, compute the fraction
of its validation traces (1{,}891 in all) that contain a labeled error; assign that value to every
held-out step of the source; and apply no smoothing, clipping or recalibration.
Table~\ref{tab:source-prior} lists the fitted values. The prior is constant within a
source and AUROC depends only on ranks, so its pooled AUROC depends only on the ordering
of these values, and smoothing or clipping could change 0.9228 only by reordering or tying
sources. The best pooled absorbing AUROC that any source-constant scorer can reach on the
held-out set is 0.9229. The oracle-fit version scores lower, 0.9140, for a mechanical
reason: every held-out Math-Shepherd and Double Delta trace contains an error, so those
two sources tie at 1.0 and the pairs between them earn only half credit.

\begin{table}[htbp]
\caption{The source prior fitted on the validation split is each source's fraction of traces
with a labeled error. Med-PRM appears only in validation.}
\label{tab:source-prior}
\centering
\small
\begin{tabular}{lr}
\toprule
Source & Fitted value \\
\midrule
Double Delta      & 1.000 \\
Math-Shepherd     & 0.748 \\
PRM-Clinic        & 0.640 \\
Qwen ProcessBench & 0.610 \\
MMLU-Pro-CoT      & 0.584 \\
ActPRM            & 0.520 \\
PRM800K           & 0.292 \\
Med-PRM           & 0.272 \\
\bottomrule
\end{tabular}
\end{table}

\FloatBarrier
\section{Held-out replication: full results}
\label{app:heldout-full}

Table~\ref{tab:heldout-full} gives every estimand for the held-out replication of
Section~\ref{sec:heldout-replication}, together with best-of-2 reranking and argmax localization, for the five
unadapted models and the three text-blind controls. Pooled raw AUROC ranks the source prior first of the eight
scorers, at 0.8952 (0.9033 when fit on validation). Global $A_{\mathrm{hazard}}$ reverses both prespecified
pairs without resolving either. Each disagreement among the estimands traces to comparisons across sources or
positions. Table~\ref{tab:heldout-path} applies the restrictions of
Table~\ref{tab:ablation-path} cumulatively to all eight scorers. Mean-macro intervals withhold the 170 of
10{,}000 draws in which a source has no comparable pair (Appendix~\ref{app:uncertainty}). The prompt
variant was chosen on GLM with validation data only, and the prespecified reproduction criterion, pooled raw
AUROC and weighted-macro $A_{\mathrm{hazard}}$ within $\pm0.002$ of Table~\ref{tab:unadapted-full} on
validation, holds for Qwen and Muse. Best-of-2 is too coarse to adjudicate either prespecified pair, with minimum detectable
differences of 0.0484 and 0.0375, but on the six model pairs it resolves, every estimand in
Table~\ref{tab:heldout-full} agrees with it in sign, and every restriction of Table~\ref{tab:ablation-path}
removes the control it targets for all five models, all of which stay above 0.5 (Table~\ref{tab:heldout-path}).

Restricted to pairs within one source, global $A_{\mathrm{hazard}}$ equals weighted-macro
$A_{\mathrm{hazard}}$; 87\% of its pairs cross sources, against 93\% of the raw-label pairs of pooled AUROC.
Those cross-source pairs favor Gemma and GLM, which is why it reverses both prespecified pairs.

On validation, the prespecified criterion fails for Gemma by 0.0022, and no recomputed
Gemma column differs from Table~\ref{tab:unadapted-full} by more; it fails for GLM by 0.0036 and for
gpt-oss by 0.0120. Mean-macro $A_{\mathrm{hazard}}$ differs by up to 0.018 (0.024 for gpt-oss), and IG was
not recomputed.

Counting controls ranked above a model that beats them at best-of-2 with an interval excluding zero,
out of all controls ranked above a model, gives 5/7 (pooled), 1/3 (mean-macro) and 1/3
(weighted-macro) under raw-label AUROC; 5/7, 5/7 and 2/4 under absorbing-label AUROC, where mean-macro
ranks relative position first of all eight scorers; 3/4 under global, 0/1 under mean- and weighted-macro,
and 0/0 under length-stratified $A_{\mathrm{hazard}}$. The one source-aware $A_{\mathrm{hazard}}$ ordering,
relative position over gpt-oss, is unresolved at best-of-2 ($+$0.0231 [$-$0.0317, 0.0665]), and length
strata remove it. Both position controls rank two solutions by length alone, so their best-of-2 accuracies
coincide.

Best-of-2 reranking covers 127 of the 1{,}427 problem groups and draws 63\% of its 19{,}094 pairs from 22 PRM800K problems and none from
Math-Shepherd or Double Delta, and its clean and flawed solutions are defined by the step labels, so it is
not final-answer accuracy. Appendix~\ref{app:bon} adds a final-answer test. The prespecified best-of-2 differences are $-$0.0108 [$-$0.0421, 0.0258] for
Qwen--Gemma and $+$0.0109 [$-$0.0142, 0.0386] for Muse--GLM, from 10{,}000 resamples of the 127 problems
within source; weighting the problems equally moves them to $+$0.0178 and $-$0.0115.

In the matched Gemma run, pooled AUROC, weighted-macro and length-stratified $A_{\mathrm{hazard}}$ pick
steps 2{,}200, 1{,}800 and 1{,}600 on validation. Held-out best-of-2 for the three picks differs by at most 0.0041, against
intervals of about $\pm0.03$, so checkpoint selection within the run is uninformative. Re-generating 2{,}168 step-1{,}600 scores with the pipeline used for steps
1{,}800 and 2{,}200 moves their pooled AUROC by 0.0007.

\begin{table}[h]
\caption{The table gives the prespecified held-out estimands, best-of-2 reranking (127 problems
and 19{,}094 clean and flawed pairs) and exploratory argmax localization, with the source prior fit on
held-out labels. The pair rows give paired differences with 95\% intervals from 10{,}000
source-stratified problem-group resamples, and $^{*}$ marks an interval that excludes zero. The last row
counts the controls ranked above a model that beats them at best-of-2 with an interval excluding zero, out
of all controls ranked above a model.}
\label{tab:heldout-full}
\centering
\resizebox{\linewidth}{!}{%
\begin{tabular}{lrrrrrrrr}
\toprule
& \multicolumn{2}{c}{AUROC, raw labels} & \multicolumn{4}{c}{$A_{\mathrm{hazard}}$} & & \\
\cmidrule(lr){2-3}\cmidrule(lr){4-7}
Scorer & Pooled & Mean-macro & Global & Mean-macro & Weighted-macro & Length-stratified & Best-of-2 & Localization \\
\midrule
Qwen3.6-27B       & 0.8237 & 0.7517 & 0.8836 & 0.8239 & 0.8612 & 0.8578 & 0.7323 & 0.5328 \\
Gemma 4 31B       & 0.7713 & 0.7712 & 0.8963 & 0.7867 & 0.8562 & 0.8446 & 0.7431 & 0.5840 \\
Muse Glimmer 30B  & 0.7214 & 0.7551 & 0.8147 & 0.7421 & 0.8001 & 0.8040 & 0.7040 & 0.3822 \\
GLM-4.7-Flash     & 0.7223 & 0.7014 & 0.8263 & 0.7142 & 0.7598 & 0.7697 & 0.6931 & 0.3702 \\
gpt-oss-20b       & 0.5470 & 0.5957 & 0.6415 & 0.6253 & 0.6391 & 0.6495 & 0.6146 & 0.2802 \\
\midrule
Source prior      & 0.8952 & 0.5000 & 0.8340 & 0.5000 & 0.5000 & 0.5000 & 0.5000 & 0.3020 \\
Relative position & 0.6126 & 0.7494 & 0.6758 & 0.6803 & 0.6650 & 0.5000 & 0.5915 & 0.3332 \\
Absolute index    & 0.6270 & 0.6520 & 0.5000 & 0.5000 & 0.5000 & 0.5000 & 0.5915 & 0.3332 \\
\midrule
\shortstack[l]{Qwen $-$ Gemma\\\phantom{0}}
  & \shortstack[r]{$+$0.0524$^{*}$\\{}[0.0375, 0.0680]} & \shortstack[r]{$-$0.0195$^{*}$\\{}[$-$0.0260, $-$0.0125]}
  & \shortstack[r]{$-$0.0127\\{}[$-$0.0283, 0.0002]} & \shortstack[r]{$+$0.0372\\{}[$-$0.0191, 0.1008]}
  & \shortstack[r]{$+$0.0050\\{}[$-$0.0042, 0.0141]} & \shortstack[r]{$+$0.0132$^{*}$\\{}[0.0013, 0.0261]}
  & \shortstack[r]{$-$0.0108\\{}[$-$0.0421, 0.0258]}
  & \shortstack[r]{$-$0.0512$^{*}$\\{}[$-$0.0700, $-$0.0320]} \\[2pt]
\shortstack[l]{Muse $-$ GLM\\\phantom{0}}
  & \shortstack[r]{$-$0.0009\\{}[$-$0.0267, 0.0253]} & \shortstack[r]{$+$0.0537$^{*}$\\{}[0.0431, 0.0653]}
  & \shortstack[r]{$-$0.0115\\{}[$-$0.0353, 0.0107]} & \shortstack[r]{$+$0.0278\\{}[$-$0.0259, 0.0707]}
  & \shortstack[r]{$+$0.0402$^{*}$\\{}[0.0232, 0.0584]} & \shortstack[r]{$+$0.0343$^{*}$\\{}[0.0139, 0.0556]}
  & \shortstack[r]{$+$0.0109\\{}[$-$0.0142, 0.0386]}
  & \shortstack[r]{$+$0.0120\\{}[$-$0.0092, 0.0328]} \\
\midrule
Control calls & 5 / 7 & 1 / 3 & 3 / 4 & 0 / 1 & 0 / 1 & 0 / 0 & & \\
\bottomrule
\end{tabular}}
\end{table}

\begin{table}[h]
\caption{The restrictions of Table~\ref{tab:ablation-path} are applied cumulatively on the held-out set to
the five unadapted models and the three text-blind controls. Rows 5 and 6 are two aggregations of the same
comparisons, and row 7 adds length strata to row 5.}
\label{tab:heldout-path}
\centering
\resizebox{\linewidth}{!}{%
\begin{tabular}{lrrrrrrrr}
\toprule
Estimand & Qwen & Gemma & Muse & GLM & gpt-oss & Source prior & Rel.\ position & Abs.\ index \\
\midrule
Pooled AUROC, raw labels   & 0.8237 & 0.7713 & 0.7214 & 0.7223 & 0.5470 & 0.8952 & 0.6126 & 0.6270 \\
$+$ absorbing labels       & 0.8192 & 0.7892 & 0.7354 & 0.7336 & 0.5296 & 0.9140 & 0.6208 & 0.6146 \\
$+$ first-error risk set   & 0.8805 & 0.8952 & 0.7944 & 0.7466 & 0.5960 & 0.8130 & 0.4964 & 0.3603 \\
$+$ exact-index strata     & 0.8836 & 0.8963 & 0.8147 & 0.8263 & 0.6415 & 0.8340 & 0.6758 & 0.5000 \\
$+$ source strata, weighted & 0.8612 & 0.8562 & 0.8001 & 0.7598 & 0.6391 & 0.5000 & 0.6650 & 0.5000 \\
$+$ source strata, mean    & 0.8239 & 0.7867 & 0.7421 & 0.7142 & 0.6253 & 0.5000 & 0.6803 & 0.5000 \\
$+$ trace-length strata    & 0.8578 & 0.8446 & 0.8040 & 0.7697 & 0.6495 & 0.5000 & 0.5000 & 0.5000 \\
\bottomrule
\end{tabular}}
\end{table}

\FloatBarrier
\section{Downstream decisions: details}
\label{app:decisions}

Best-of-2 uses the 127 held-out problems that have both a clean and a flawed solution. Gemma reaches
0.7157 $[0.6540,0.7677]$ and gpt-oss 0.6518 $[0.6161,0.6899]$. Within corpora, both verifiers beat
the relative-position rule on PRM800K, by $0.1658$ $[0.0707,0.2359]$ and $0.1040$ $[0.0575,0.1533]$,
while on PRM-Clinic the rule beats gpt-oss by $0.0554$ $[0.0037,0.1195]$. The problems are distributed as
follows:
51 from MMLU-Pro-CoT, 45 from PRM-Clinic, 22 from PRM800K, 6 from Qwen ProcessBench and 3
from ActPRM. PRM800K supplies 63.4\% of the 19{,}094 pairs, so we also weight each problem
equally; the conclusions hold, with Gemma at 0.7156 $[0.6777,0.7516]$, gpt-oss at 0.6363
$[0.5985,0.6731]$ and relative position at 0.5801, Gemma$-$gpt-oss $+0.0793$
$[0.0305,0.1251]$ and gpt-oss$-$relative position $+0.0562$ $[0.0109,0.1043]$. The
validation set offers only 102 such pairs in 65 problems, too few for a downstream test.
Table~\ref{tab:per-corpus} gives the per-corpus comparison for the three held-out corpora with more than
20 such problems.

\begin{table}[htbp]
\caption{Held-out corpora with more than 20 problems that have a clean and a flawed solution. The rule is relative position. Absorbing labels change step AUROC only on PRM-Clinic, where Gemma, gpt-oss and the rule reach 0.5344, 0.4940 and 0.7306.}
\label{tab:per-corpus}
\centering
\footnotesize
\setlength{\tabcolsep}{2.6pt}
\begin{tabular}{lrrrrrrrrr}
\toprule
& \multicolumn{3}{c}{Step AUROC} & \multicolumn{3}{c}{Length-strat.\ $A_{\mathrm{hazard}}$} & \multicolumn{3}{c}{Best-of-2} \\
\cmidrule(lr){2-4}\cmidrule(lr){5-7}\cmidrule(lr){8-10}
Corpus (problems) & Gemma & gpt-oss & Rule & Gemma & gpt-oss & Rule & Gemma & gpt-oss & Rule \\
\midrule
PRM800K (22) & 0.8611 & 0.7839 & 0.9275 & 0.8147 & 0.7510 & 0.5000 & 0.7458 & 0.6839 & 0.5800 \\
MMLU-Pro-CoT (51) & 0.8630 & 0.7918 & 0.7858 & 0.8879 & 0.7868 & 0.5000 & 0.8185 & 0.7341 & 0.6163 \\
PRM-Clinic (45) & 0.5791 & 0.5659 & 0.4915 & 0.5865 & 0.5798 & 0.5000 & 0.6177 & 0.5555 & 0.6108 \\
\bottomrule
\end{tabular}
\end{table}

Table~\ref{tab:wrong-calls} lists every case in which one of the six standard AUROC
summaries or an $A_{\mathrm{hazard}}$ form ranks a text-blind control above a trained
verifier on held-out data, with the source prior fit on the held-out labels. Fit on
validation instead, the prior also outranks Gemma under pooled absorbing AUROC, 0.9228
against 0.9151 (Appendix~\ref{app:source-prior}). At best-of-2, gpt-oss beats relative
position by $+0.0603$ $[0.0220,0.0938]$ and the source prior by $+0.1518$
$[0.1161,0.1899]$, and Gemma beats both by more, so each listed ordering is the wrong call
for reranking whenever its interval excludes zero.

\begin{table}[htbp]
\caption{The table lists every text-blind control ranked above a trained verifier on held-out data,
with paired 95\% intervals from 10{,}000 source-stratified problem-group resamples on the 40{,}445 rows
both verifiers scored. Mean-macro absorbing AUROC withholds 169 draws.}
\label{tab:wrong-calls}
\centering
\small
\setlength{\tabcolsep}{3pt}
\begin{tabular}{llr}
\toprule
Estimand & Control minus verifier & Difference [95\% interval] \\
\midrule
Pooled AUROC, raw & source prior $-$ gpt-oss & $+0.0393$ [0.0285, 0.0507] \\
Pooled AUROC, absorbing & source prior $-$ gpt-oss & $+0.0613$ [0.0497, 0.0737] \\
Mean-macro AUROC, raw & relative position $-$ gpt-oss & $+0.0179$ [0.0013, 0.0349] \\
Weighted-macro AUROC, raw & relative position $-$ gpt-oss & $+0.0182$ [$-0.0038$, 0.0431] \\
Mean-macro AUROC, absorbing & relative position $-$ Gemma & $+0.0343$ [0.0191, 0.0512] \\
Mean-macro AUROC, absorbing & relative position $-$ gpt-oss & $+0.1666$ [0.1475, 0.1859] \\
Mean-macro AUROC, absorbing & absolute index $-$ gpt-oss & $+0.0752$ [0.0541, 0.0973] \\
Weighted-macro AUROC, absorbing & relative position $-$ gpt-oss & $+0.0683$ [0.0467, 0.0917] \\
Weighted-macro AUROC, absorbing & absolute index $-$ gpt-oss & $+0.0015$ [$-0.0210$, 0.0249] \\
Global $A_{\mathrm{hazard}}$ & source prior $-$ gpt-oss & $+0.0192$ [0.0007, 0.0405] \\
Source-aware $A_{\mathrm{hazard}}$, all forms & none & \\
\bottomrule
\end{tabular}
\end{table}

For the calibration case, Platt scaling is fit per source on validation with native
labels and frozen. Every slope is positive (Gemma 0.035 to 0.253, gpt-oss 0.033 to 0.190),
so the map is strictly increasing within each source and cannot change any within-source
or within-problem ranking; and we checked that every source-aware
$A_{\mathrm{hazard}}$, mean- and weighted-macro AUROC, best-of-2 and localization are
identical to full precision. Table~\ref{tab:calibration} shows what moves. Global
$A_{\mathrm{hazard}}$, which still compares sources, also comes to prefer calibrated
gpt-oss over Gemma, 0.8946 against 0.8932, and trace-selection AUROC, which pools traces across problems and sources, rises
for gpt-oss from 0.8027 to 0.8472 without changing a single within-problem choice.
Calibrating Gemma as well restores the pooled order, again without changing any
reranking decision.

\begin{table}[htbp]
\caption{Per-source calibration changes pooled metrics on held-out data but no within-source
ranking. Mean- and weighted-macro AUROC are also unchanged (Gemma 0.8229 and 0.8195; gpt-oss 0.7316 and 0.7440).}
\label{tab:calibration}
\centering
\small
\setlength{\tabcolsep}{3pt}
\resizebox{\linewidth}{!}{%
\begin{tabular}{lrrrrrrrr}
\toprule
& \multicolumn{2}{c}{Pooled AUROC} & \multicolumn{3}{c}{$A_{\mathrm{hazard}}$} & & & \\
\cmidrule(lr){2-3}\cmidrule(lr){4-6}
Scorer & Raw & Absorbing & Global & Weighted-macro & Length-strat. & Trace selection & Best-of-2 & Localization \\
\midrule
Gemma 4 31B                  & 0.9248 & 0.9151 & 0.8932 & 0.7925 & 0.7723 & 0.8709 & 0.7157 & 0.4555 \\
\quad calibrated per source  & 0.9502 & 0.9553 & 0.9160 & 0.7925 & 0.7723 & 0.8787 & 0.7157 & 0.4555 \\
gpt-oss-20b                  & 0.8559 & 0.8528 & 0.8152 & 0.7324 & 0.7304 & 0.8027 & 0.6518 & 0.4258 \\
\quad calibrated per source  & 0.9366 & 0.9423 & 0.8946 & 0.7324 & 0.7304 & 0.8472 & 0.6518 & 0.4258 \\
\bottomrule
\end{tabular}}
\end{table}

\FloatBarrier
\section{Sensitivity to step segmentation}
\label{app:segmentation}

Two parts of the answer are exact. First, the guarantees hold under any segmentation:
whatever strata a segmentation induces, the source-aware variants give exactly 0.5 to every
function of source and index, and the length-stratified variant to every function of
source, index and length. Second, global, mean-macro and weighted-macro
$A_{\mathrm{hazard}}$ depend on a trace only through its steps up to and including the
first error, so for any scorer that reads only the prefix, as every verifier does,
splitting, merging or deleting the post-error suffix leaves them unchanged. Truncating
every held-out trace after its first error, the PRM800K and ActPRM protocol, leaves both
verifiers' values identical to four decimals, whereas pooled absorbing AUROC moves Gemma
from 0.9151 to 0.8754, because an erroneous trace contributes $T_t-f_t$ error-labeled
steps. Truncation changes trace length, so the length-stratified variant regroups its
comparisons (Gemma 0.7723 to 0.7115) while its guarantee is unaffected.

Granularity before the first error changes the task, because coarser steps leave fewer
candidate locations. We approximate a twice-coarser segmentation by merging consecutive
step pairs at two boundary offsets; a merged step is incorrect if either part is, and its
score is the larger of its two sub-step scores, each computed on the same text.
Table~\ref{tab:segmentation} shows that values move but the order of the two verifiers is
preserved, and every text-blind control stays at exactly 0.5 under length strata. The
source-aware variants never compare steps produced under different segmentation
conventions, which matters because held-out sources range from 3.6 steps per trace
(Math-Shepherd) to 21.3 (Double Delta), and IG's structural baseline measures context length in
tokens rather than in steps.

\begin{table}[htbp]
\caption{The table reports the estimands under three re-segmentations of the held-out set.
Truncation is exact, and merging step pairs approximates a coarser segmentation. The final-step
rule flags only the last step of each trace.}
\label{tab:segmentation}
\centering
\small
\setlength{\tabcolsep}{3pt}
\begin{tabular}{lrrrrrr}
\toprule
& \multicolumn{2}{c}{Pooled AUROC} & \multicolumn{4}{c}{$A_{\mathrm{hazard}}$} \\
\cmidrule(lr){2-3}\cmidrule(lr){4-7}
Scorer & Raw & Absorbing & Global & Weighted-macro & Mean-macro & Length-strat. \\
\midrule
\multicolumn{7}{l}{\emph{Original: 5{,}389 traces, 40{,}475 steps}} \\
Gemma 4 31B       & 0.9248 & 0.9151 & 0.8932 & 0.7925 & 0.7963 & 0.7723 \\
gpt-oss-20b       & 0.8559 & 0.8528 & 0.8152 & 0.7324 & 0.7269 & 0.7304 \\
Relative position & 0.6126 & 0.6208 & 0.6758 & 0.6650 & 0.6803 & 0.5000 \\
Absolute index    & 0.6270 & 0.6146 & 0.5000 & 0.5000 & 0.5000 & 0.5000 \\
Final step        & 0.5604 & 0.5700 & 0.5947 & 0.6386 & 0.6425 & 0.5000 \\
\midrule
\multicolumn{7}{l}{\emph{Truncated after the first error: 29{,}530 steps}} \\
Gemma 4 31B       & 0.8754 & 0.8754 & 0.8932 & 0.7925 & 0.7963 & 0.7115 \\
gpt-oss-20b       & 0.8066 & 0.8066 & 0.8152 & 0.7324 & 0.7269 & 0.6474 \\
Relative position & 0.5796 & 0.5796 & 0.7652 & 0.7943 & 0.7991 & 0.5000 \\
Absolute index    & 0.3603 & 0.3603 & 0.5000 & 0.5000 & 0.5000 & 0.5000 \\
Final step        & 0.9578 & 0.9578 & 0.9790 & 0.9656 & 0.9728 & 0.5000 \\
\midrule
\multicolumn{7}{l}{\emph{Step pairs merged, offset 0: 21{,}494 steps}} \\
Gemma 4 31B       & 0.9249 & 0.9215 & 0.8982 & 0.7729 & 0.8178 & 0.7589 \\
gpt-oss-20b       & 0.8600 & 0.8619 & 0.8232 & 0.6926 & 0.7239 & 0.6886 \\
Relative position & 0.5771 & 0.5910 & 0.5900 & 0.6225 & 0.6346 & 0.5000 \\
Absolute index    & 0.5800 & 0.5775 & 0.5000 & 0.5000 & 0.5000 & 0.5000 \\
Final step        & 0.5839 & 0.6026 & 0.6351 & 0.6754 & 0.6782 & 0.5000 \\
\midrule
\multicolumn{7}{l}{\emph{Step pairs merged, offset 1: 24{,}370 steps}} \\
Gemma 4 31B       & 0.9203 & 0.9183 & 0.8931 & 0.7776 & 0.7819 & 0.7685 \\
gpt-oss-20b       & 0.8535 & 0.8561 & 0.8105 & 0.7110 & 0.7085 & 0.7314 \\
Relative position & 0.6333 & 0.6470 & 0.6637 & 0.6467 & 0.6584 & 0.5000 \\
Absolute index    & 0.6268 & 0.6269 & 0.5000 & 0.5000 & 0.5000 & 0.5000 \\
Final step        & 0.5906 & 0.6075 & 0.6169 & 0.6336 & 0.6346 & 0.5000 \\
\bottomrule
\end{tabular}
\end{table}

\section{Audit of ProcessBench}
\label{app:processbench}

The pair accounting of Section~\ref{sec:pair-budget} needs only labels, so it can audit a
public benchmark without any model. We expand the first-error annotations of ProcessBench
\citep{zheng2025processbench} into absorbing step labels for all 3{,}400 traces and
25{,}697 steps of its four subsets. Of the 162{,}897{,}990 positive--negative pairs of
pooled step AUROC, 2.27\% share a subset and an index, 26.79\% share a subset only and
70.94\% cross subsets, so 92.2\% of the within-subset pairs compare different indices.
Text-blind position scores exploit this within every subset, with no cross-subset pair
involved: relative position reaches step AUROC 0.7067 on GSM8K, 0.7144 on MATH, 0.7404 on
OlympiadBench and 0.7684 on Omni-MATH (0.7391 pooled), and absolute index 0.7018, 0.7150,
0.7065 and 0.7449 (0.7229 pooled). Weighted-macro $A_{\mathrm{hazard}}$ gives absolute
index exactly 0.5 and relative position 0.5739, and length-stratified
$A_{\mathrm{hazard}}$ gives both exactly 0.5. ProcessBench itself scores the predicted
first-error location and reports the harmonic mean of accuracy on erroneous and correct traces,
not step AUROC, so this audit shows what step AUROC would reward on its labels, not a weakness
of its own metric. Section~\ref{sec:matched-training} applies ProcessBench's own thresholded
readout to our verifiers.

\section{Final-answer best-of-N}
\label{app:bon}

Section~\ref{sec:decisions} judges selection by step labels. This appendix tests the two trained verifiers, the five unadapted models and the three text-blind controls on fresh solutions that are judged only by their final answers, with up to eight candidates per problem. The problems, candidates, scorers, selection rule and comparisons were fixed before any candidate was scored.

\paragraph{Problems and candidates.} We take the 500 PRM800K test problems with their reference answers~\citep{lightman2024lets} and drop the 88 that also appear in training or validation, which leaves 412. We add 400 questions drawn at random from the MMLU-Pro test split~\citep{wang2024mmlu}, the source of MMLU-Pro-CoT, skipping the 18 drawn questions that appear in training or validation. Qwen3.6-27B, with thinking disabled, writes eight solutions to each of the 812 problems at temperature 1.0 and with at most 2{,}048 tokens, one step per line. All 6{,}496 solutions follow this format, with 16.3 steps on average. A MATH solution is correct if the math-verify library confirms that its last boxed expression equals the reference answer, and an MMLU-Pro solution is correct if the letter it states is the key. Mean accuracy is 0.9333 on MATH and 0.8309 on MMLU-Pro.

\paragraph{Scoring and selection.} Every scorer is applied exactly as on the held-out set, with generated-rationale scoring for the trained verifiers and forced-verdict scoring for the unadapted models. A solution's score is its maximum step score, the scorer selects the solution with the lowest score, and tied solutions share the credit. Best-of-$N$ accuracy averages the correctness of the selected solution over all $N$-subsets of the eight candidates, with each problem weighted equally. The source prior gives every solution of a problem the same score, so it chooses at random, and both position rules choose the solution with the fewest steps. Only the 125 problems with both correct and incorrect solutions can separate two selectors, so trained Gemma scored only their 1{,}000 solutions, which is the one deviation from the plan. With the same pipeline, both trained verifiers re-scored the 280 held-out traces of the re-generation check in Appendix~\ref{app:heldout-full}, and on the steps scored in both runs, their pooled raw AUROC differs from that of the released held-out scores by 0.0001 for Gemma and 0.0006 for gpt-oss. Intervals come from 10{,}000 problem resamples stratified by benchmark.

\begin{table}[h]
\caption{Final-answer best-of-$N$ accuracy on 812 problems (412 PRM800K and 400 MMLU-Pro), each weighted equally, with a 95\% interval for $N=8$; the last two columns give $N=8$ on each benchmark. At $N=1$ every selector scores the mean accuracy, 0.8829. The source prior chooses at random, and both position rules choose the solution with the fewest steps. Only the 125 problems with both correct and incorrect solutions can separate two selectors.}
\label{tab:bon}
\centering
\small
\setlength{\tabcolsep}{4pt}
\begin{tabular}{lccccc}
\toprule
Selector & $N=2$ & $N=4$ & $N=8$ & MATH & MMLU-Pro \\
\midrule
Gemma, trained & 0.8931 & 0.8989 & 0.9015 $[0.8805,0.9212]$ & 0.9539 & 0.8475 \\
gpt-oss, trained & 0.8878 & 0.8913 & 0.8904 $[0.8695,0.9113]$ & 0.9442 & 0.8350 \\
Gemma, unadapted & 0.8964 & 0.9050 & 0.9101 $[0.8904,0.9286]$ & 0.9587 & 0.8600 \\
gpt-oss, unadapted & 0.8873 & 0.8910 & 0.8972 $[0.8760,0.9167]$ & 0.9438 & 0.8492 \\
Qwen, unadapted & 0.8921 & 0.8969 & 0.8990 $[0.8781,0.9193]$ & 0.9442 & 0.8525 \\
GLM, unadapted & 0.8889 & 0.8899 & 0.8875 $[0.8664,0.9078]$ & 0.9446 & 0.8287 \\
Muse, unadapted & 0.8914 & 0.8965 & 0.9018 $[0.8815,0.9212]$ & 0.9521 & 0.8500 \\
Source prior & 0.8829 & 0.8829 & 0.8829 $[0.8638,0.9016]$ & 0.9333 & 0.8309 \\
Fewest steps & 0.8858 & 0.8862 & 0.8865 $[0.8663,0.9064]$ & 0.9310 & 0.8407 \\
\midrule
Majority vote & 0.8915 & 0.9030 & 0.9070 $[0.8867,0.9261]$ & 0.9563 & 0.8562 \\
Oracle & 0.9112 & 0.9283 & 0.9409 $[0.9249,0.9557]$ & 0.9733 & 0.9075 \\
\bottomrule
\end{tabular}
\end{table}

\paragraph{Prespecified comparisons.} At $N=8$, every model resolves a gain over random choice except trained gpt-oss and unadapted GLM, whose gains of 0.0075 and 0.0047 are unresolved. No selector resolves a gain over majority vote, which itself resolves a lead over trained gpt-oss, unadapted GLM and both position rules. In the calibration case, trained Gemma leads trained gpt-oss by $+0.0111$ $[0.0000,0.0234]$. It chooses better on 16 of the 23 problems on which the two differ, but the interval reaches zero, so the difference is unresolved. Trained gpt-oss leads the source prior, which pooled AUROC ranks above it, by $+0.0075$ $[-0.0025,0.0174]$, also unresolved. On MATH, trained Gemma beats the relative-position rule, which per-corpus AUROC ranks first on PRM800K, by $+0.0229$ $[0.0101,0.0371]$. Among the unadapted models, Muse beats GLM by $+0.0143$ $[0.0027,0.0265]$, the order the headline gives, and Gemma beats Qwen by $+0.0111$ $[0.0006,0.0222]$, against Qwen's resolved lead in pooled AUROC and its nominal lead in the headline. Qwen judges its own solutions here, so this pair is the least comparable to the held-out setting.

\paragraph{Agreement with the held-out metrics.} This secondary analysis compares the point-estimate order of each metric with best-of-8. Best-of-8 resolves 19 of the 45 pairs of the ten scorers, counting the two position rules separately although they choose identically. Pooled AUROC orders 12 of these pairs the same way with raw labels and 13 with absorbing labels, mean-macro AUROC 19 and 11, weighted-macro AUROC 19 and 17, and global $A_{\mathrm{hazard}}$ 16. Mean-macro, weighted-macro and length-stratified $A_{\mathrm{hazard}}$ each order 18. Pooled AUROC disagrees mainly by ranking the source prior above models that choose better than chance, and mean-macro absorbing AUROC mainly by ranking a position rule above models that beat it. The one pair that the headline and the other source-aware first-error metrics order differently from best-of-8 is unadapted Gemma against Qwen. Raw macro AUROC orders all 19 pairs the same way as best-of-8. The metrics that pool sources or keep absorbing labels without the first-error restriction therefore disagree most often, but the test does not separate the headline from raw macro AUROC.

\paragraph{Grader check.} A hand check of 50 graded solutions found one grading error. Inspecting every MATH problem with both correct and incorrect solutions then found two problems in which all eight solutions reach the reference answer, but math-verify rejects 10 of them because they write 10 as 10\% or 12 as ``12th grade''. Regrading these 10 solutions as correct leaves the verdict of every prespecified comparison unchanged except Gemma against Qwen, which becomes $+0.0099$ $[-0.0006,0.0209]$, unresolved.

\FloatBarrier
\section{Reproducibility}
\label{app:reproducibility}

Together with the computation design of Appendix~\ref{app:ablation}, this appendix specifies
every analysis of the supplementary data in enough detail to re-implement it. The other analyses
reuse its labels, pair engine and aggregations where they need them and, unless stated
otherwise, draw their intervals as in Appendix~\ref{app:uncertainty}, with a fixed seed for each
analysis and one draw shared by all scorers, so differences are paired. Best-of-2 reranking keeps the held-out problems that have
both a clean and a flawed solution, scores each solution by its maximum step score, and credits
every (clean, flawed) pair with 1 when the clean solution scores lower and with $\tfrac{1}{2}$ on
a tie. Its accuracy pools the pairs, a sensitivity check weights problems equally, and its
resampling draws problems within source. The per-corpus protocol computes step AUROC within one
corpus, the calibration case fits Platt scaling per source on validation with native labels and
applies it unchanged to held-out data, and the wrong-call intervals compare each text-blind
control with a trained verifier on the rows both scored (Appendix~\ref{app:decisions}). The
closeness-to-end controls of Section~\ref{sec:ablation} score a step by whether it is the final
step or by minus the number of steps after it. The unadapted models are scored as in
Appendix~\ref{app:prompt}, with $P(\texttt{INVALID})$ taken as the softmax over the
log-likelihoods of \texttt{VALID} and \texttt{INVALID} after the \texttt{Verdict:} marker. In the
checkpoint-selection check of Appendix~\ref{app:heldout-full}, each estimand picks one of the 23
validation checkpoints of the matched Gemma run, an exact tie going to the earlier one, and the
picks are compared on held-out data by best-of-2.

Three analyses need labels but no verifier. The label intervention scores every step of the
labeled test partition by $i/T_t$, replaces each trace's native labels with absorbing ones while
keeping traces, scores, lengths and first errors fixed, and recomputes step AUROC per corpus
(Appendix~\ref{app:label-intervention}). The ProcessBench audit expands each first-error
annotation into absorbing step labels and computes the pair shares of
equation~\eqref{eq:pair-budget} and the position controls within each subset
(Appendix~\ref{app:processbench}). The segmentation tests either truncate every trace after its
first error, which changes no score, or merge consecutive pairs of steps, labeling a merged step
incorrect when either part is and scoring it by the larger of the two scores
(Appendix~\ref{app:segmentation}). For the final-answer test of Appendix~\ref{app:bon}, the
prompts ask for short steps, one per line, each opening with \texttt{Step $k$:}. Each solution
is split at these markers or, if it has none, at blank lines, falling back to line breaks when
that leaves a single piece, and it is graded by its last boxed expression with math-verify on
MATH and by its stated letter on MMLU-Pro. A selector takes the solution with the lowest maximum
step score, ranks a solution without a scored step last and splits the credit among ties.
Best-of-$N$ averages over all $N$-subsets of the eight solutions, majority vote groups final
answers into classes of equal letters or of math-verify-equivalent expressions, and intervals
use 10{,}000 problem resamples stratified by benchmark.

\end{document}